\pdfoutput=1
\documentclass{article}

\usepackage[english]{babel}

\usepackage[letterpaper,top=2cm,bottom=2cm,left=3cm,right=3cm,marginparwidth=1.75cm]{geometry}

\usepackage{amsmath}
\usepackage{amssymb}
\usepackage{amsthm}
\usepackage{graphicx}
\usepackage{algorithm}
\usepackage{algpseudocode}
\usepackage{booktabs}
\usepackage{enumitem}
\usepackage{xcolor}
\usepackage[colorlinks=true, allcolors=blue]{hyperref}

\newtheorem{remark}{Remark}

\algrenewcommand\algorithmicrequire{\textbf{Input:}}
\algrenewcommand\algorithmicensure{\textbf{Output:}}

\title{\texttt{h2-tsne}: Linear-Time t-SNE via\\
\texorpdfstring{$\mathcal{H}^2$}{H2} Matrix-Vector Multiplication}
\author{Xin Xing\thanks{Email: \href{mailto:xxing02@gmail.com}{xxing02@gmail.com}}}
\date{\today}

\begin{document}
\maketitle

\begin{abstract}
t-Distributed stochastic neighbor embedding (t-SNE) is one of the most widely used tools for
visualizing high-dimensional data, but every iteration requires the repulsive forces between
all pairs of embedded points, an $O(N^2)$ computation. Existing accelerations approximate
these forces with Barnes--Hut trees, at $O(N\log N)$ cost, or with FFT-based interpolation on
a regular grid, whose accuracy is set by discretization parameters and which released
implementations provide only in one and two dimensions. We present \texttt{h2-tsne}, which computes the repulsive forces as
$1+d$ matrix-vector products with a single translation-invariant kernel matrix on the
$d$-dimensional embedding, evaluated in $O(N)$ time with $\mathcal{H}^2$
matrices under one error tolerance. The computation can be reduced further without sacrificing
embedding quality: reusing the repulsive \emph{force} rather than the $\mathcal{H}^2$
matrix, whose entries depend on the embedding, amortizes the construction cost to $O(N/r)$
per iteration for a rebuild period $r$. On a single-cell atlas with up to one million points, \texttt{h2-tsne} scales
linearly in $N$. In two dimensions, at embedding quality matched to FFT-based FIt-SNE, it
optimizes $2.1$--$4.0\times$ faster on one thread and $4.7$--$11.6\times$ faster on twelve
threads. In three dimensions, where FIt-SNE falls back to its Barnes--Hut gradient,
\texttt{h2-tsne} is $2.9$--$5.1\times$ faster on one thread and $9.4$--$15.6\times$ faster
on twelve threads. \texttt{h2-tsne} is available as
the open-source Python package \texttt{tsne-h2pack}.
\end{abstract}

\section{Introduction}

t-SNE \cite{maaten2008tsne} is a standard tool for visualizing high-dimensional data. For
large datasets, its cost is dominated by the repulsive forces: every gradient step involves
all pairs of embedded points, an $O(N^2)$ computation. Two families of
approximations make t-SNE practical at scale. Barnes--Hut t-SNE
\cite{maaten2014bh} groups distant points with a space-partitioning tree, at
$O(N\log N)$ cost per iteration. FIt-SNE \cite{linderman2019fitsne} and openTSNE
\cite{policar2024opentsne} interpolate the points onto a regular grid and evaluate the
interactions with the fast Fourier transform (FFT), at $O(N)$ cost for a fixed grid. Both
families control accuracy through discretization parameters (an opening angle, or an
interpolation order and a grid resolution) rather than a target error. The FFT grid also
grows exponentially with the embedding dimension, and no released FFT-based implementation
provides a gradient for three-dimensional embeddings: FIt-SNE and openTSNE fall back to
Barnes--Hut, and the GPU implementations tsne-cuda \cite{chan2018tsnecuda} and RAPIDS cuML
\cite{raschka2020cuml} support only two dimensions.

We take an algebraic view instead. The repulsive forces are exactly $1+d$ matrix-vector
products with a single $N \times N$ kernel matrix $W$, with
$w_{ij} = (1 + \|\mathbf{y}_i - \mathbf{y}_j\|^2)^{-2}$, defined on the $d$-dimensional
embedding, and the normalization constant of t-SNE can be read off from the same products.
Smooth, translation-invariant kernel matrices in two or three dimensions are the classical
use case of $\mathcal{H}^2$ matrices \cite{hackbusch2002h2}, which compress the
off-diagonal blocks into low-rank form and multiply by a vector in $O(N)$ time under a
single relative tolerance. We compute these products with the $\mathcal{H}^2$ library H2Pack
\cite{huang2021h2pack}.

The computation can be reduced further at matched embedding quality. Constructing
the $\mathcal{H}^2$ matrix costs about as much as multiplying it by all $1+d$ vectors, and the matrix changes at
every iteration, so we amortize the construction over several iterations. The natural
approach, reusing the $\mathcal{H}^2$ matrix across iterations, turns out to be unstable:
frozen kernel weights applied to growing separations produce a repulsion that grows with
distance instead of decaying. We instead reuse the repulsive \emph{force}, which turns the
optimizer into gradient descent with a delayed repulsive gradient. This is stable, performs
both the construction and the multiplication on only $293$ of every $1{,}000$ iterations,
and reaches the same embedding quality as FIt-SNE (Section~\ref{sec:quality}).

\begin{figure}[t]
\centering
\includegraphics[width=\textwidth]{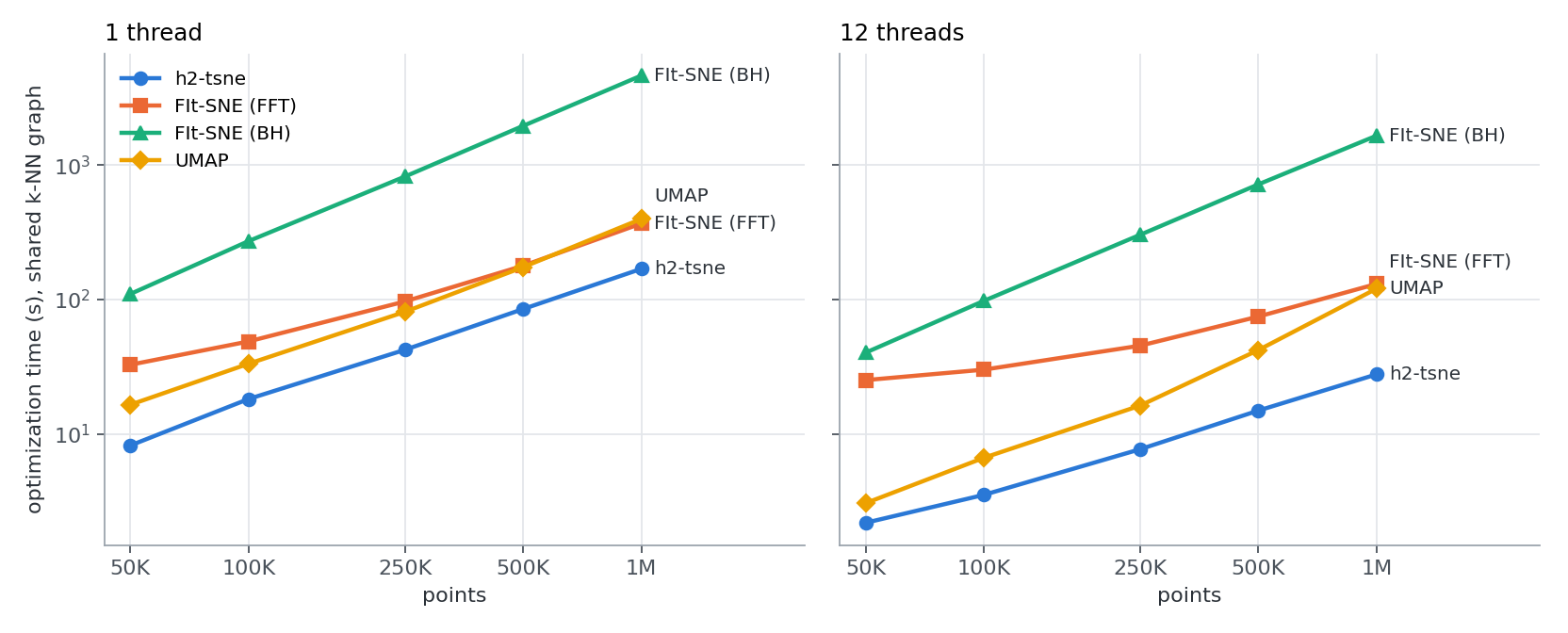}
\caption{Optimization time ($1{,}000$ iterations, neighbor search excluded) against the
number of points on the 10x Mouse dataset, on $1$ thread (left) and $12$ threads (right),
on log--log axes. All methods run on the CPU of one Apple M5 Max laptop ($12$ performance
cores); no GPU is used. Both t-SNE codes optimize the same $P$ from one shared
PyNNDescent graph; UMAP (a different objective) is shown for reference. Means over three
repetitions; the spread over repetitions is at most $15\%$. Figure~\ref{fig:opt_time_all}
shows all four thread counts.}
\label{fig:opt_time}
\end{figure}

Figure~\ref{fig:opt_time} summarizes the outcome in two dimensions. On subsamples of a
single-cell atlas from $50$K to $1$M points, \texttt{h2-tsne} reaches the same embedding
quality as the FFT-based FIt-SNE in a fraction of its optimization time, at
every size and thread count, and its cost grows linearly with $N$.

\paragraph{Contributions.}
\begin{itemize}[leftmargin=*]
  \item \textbf{Reformulation.} We express the t-SNE repulsive force and its normalization
        constant through $1+d$ products with one translation-invariant kernel matrix,
        which $\mathcal{H}^2$ matrices evaluate in $O(N)$ time
        (Sections~\ref{sec:reform_sub}--\ref{sec:h2rep}).
  \item \textbf{Stable amortization.} We show, by analysis and experiment, that reusing the
        $\mathcal{H}^2$ matrix across iterations is unstable for reasons unrelated to the
        approximation tolerance, and that reusing the force is stable, which amortizes the
        construction cost (Section~\ref{sec:reuse}).
  \item \textbf{Efficient implementation.} We compute all $1+d$ products in one pass over
        the $\mathcal{H}^2$ matrix, reorder the points for memory locality, and run the
        sparse attractive pass in single precision. None of these changes the embedding
        beyond the accepted tolerance, and together they contribute more to the measured
        speed than the improvement in asymptotic cost (Section~\ref{sec:cost}).
  \item \textbf{Quality-matched evaluation.} On $50$K--$1$M points with a shared neighbor
        graph and identical affinities, \texttt{h2-tsne} optimizes $2.1$--$4.0\times$
        faster than FFT-based FIt-SNE on one thread and $4.7$--$11.6\times$ faster on
        twelve at matched quality in two dimensions. In three dimensions, where FIt-SNE uses
        its Barnes--Hut gradient, it is $2.9$--$5.1\times$ faster on one thread and
        $9.4$--$15.6\times$ faster on twelve. We also find that neighbor search now dominates the
        end-to-end time in two dimensions.
\end{itemize}
Our implementation is available as the open-source Python package \texttt{tsne-h2pack};
its documentation and source code are at
\url{https://xinxing02.github.io/tsne-h2pack-python/}.

\section{Related work}
\label{sec:related}

\paragraph{Accelerating t-SNE.}
The original t-SNE \cite{maaten2008tsne} computes all pairwise forces exactly. Barnes--Hut
t-SNE \cite{maaten2014bh} sparsifies the attractive forces with a $k$-nearest-neighbor ($k$NN) graph
and approximates the repulsive forces with a quadtree or octree rebuilt at every iteration,
at $O(N\log N)$ cost. FIt-SNE \cite{linderman2019fitsne} replaces the tree with polynomial
interpolation on an equispaced grid and evaluates the grid interactions, a Toeplitz
convolution, with the FFT; openTSNE \cite{policar2024opentsne} provides an independent
implementation of the same scheme, and tsne-cuda \cite{chan2018tsnecuda} a GPU
implementation, which RAPIDS cuML \cite{raschka2020cuml} also adopts. FFT interpolation costs $O(N)$ for a fixed grid, but the
grid adapts to the bounding box of the embedding, its size grows as $N_{\mathrm{int}}^d$,
and higher accuracy is limited by the Runge phenomenon on equispaced nodes.
Appendix~\ref{app:approx} compares these methods in detail. All of them, including ours,
use the sparse $k$NN affinities and differ only in the repulsive term.

\paragraph{Hierarchical matrices.}
$\mathcal{H}^2$ matrices \cite{hackbusch2002h2} represent kernel matrices with nested
low-rank bases and support $O(N)$ matrix-vector products; they are an algebraic counterpart
of the fast multipole method \cite{greengard1987fmm}. The proxy point method, analyzed in \cite{xing2020proxy}, computes the bases
by interpolative decomposition \cite{cheng2005compression} without forming kernel blocks,
and H2Pack \cite{huang2021h2pack} implements it for kernels in two and three dimensions.
These methods are usually applied when one matrix is multiplied many times, so that its
construction is amortized. In t-SNE the matrix changes at every iteration, but each matrix
is multiplied by $1+d$ vectors, so its construction is already partially amortized within
an iteration. Amortizing it further across iterations, correctly, is the main technical
question of this paper.

\section{Background: t-SNE}
\label{sec:tsne}

In this section, we review t-SNE and identify the part of each iteration that dominates
its cost. The motivation of the method, including the crowding problem and the choice of a
heavy-tailed kernel in the embedding, is recalled in Appendix~\ref{app:perplexity}.

\subsection{High-dimensional similarities}

Let $\{\mathbf{x}_i\}_{i=1}^N \subset \mathbb{R}^D$ denote the data points. t-SNE measures
the similarity of $\mathbf{x}_j$ to $\mathbf{x}_i$ by the conditional probability
\[
    p_{j|i} = \frac{\exp\!\left(-\|\mathbf{x}_i - \mathbf{x}_j\|^2 / 2\sigma_i^2\right)}
                   {\displaystyle\sum_{k \neq i} \exp\!\left(-\|\mathbf{x}_i - \mathbf{x}_k\|^2 / 2\sigma_i^2\right)},
\]
where the bandwidth $\sigma_i$ is chosen so that the perplexity of the distribution
$P_i = \{p_{j|i}\}_{j \neq i}$ equals a user-specified value,
\[
    \operatorname{Perp}(P_i) = 2^{H(P_i)} = \text{Perplexity}.
\]
Here $H(P_i) = -\sum_j p_{j|i}\log_2 p_{j|i}$ is the Shannon entropy of $P_i$, and the
perplexity can be viewed as the effective number of neighbors of $\mathbf{x}_i$
(Appendix~\ref{app:perplexity}). Typical perplexity values range from $5$ to $50$, and
$\sigma_i$ is computed by bisection. The joint probabilities are the symmetrized
conditional probabilities
\[
    p_{ij} = \frac{p_{j|i} + p_{i|j}}{2N}.
\]
In practice, only the $k \approx 3 \times \text{Perplexity}$ nearest neighbors of each
point contribute significant probability mass, so $P$ is stored as a sparse matrix with
$O(Nk)$ nonzeros.

Computing the exact $k$NN graph costs $O(N^2 D)$, which is
prohibitive for large $N$. Approximate nearest-neighbor (ANN) methods are used instead, at
the expense of a small error in the neighbor lists. Since only the top-$k$ neighbors matter
and $p_{ij}$ decays rapidly, this approximation has little effect on the final embedding.
The search used in this paper is described in Appendix~\ref{app:pipeline}.

\subsection{Low-dimensional similarities}

Let $\{\mathbf{y}_i\}_{i=1}^N \subset \mathbb{R}^d$ denote the embedding, with $d = 2$ or
$3$. t-SNE measures similarities in the embedding by a Student $t$-distribution with one
degree of freedom (a Cauchy distribution),
\begin{equation}
    q_{ij} = \frac{(1 + \|\mathbf{y}_i - \mathbf{y}_j\|^2)^{-1}}
                  {\displaystyle\sum_{k \neq l}(1 + \|\mathbf{y}_k - \mathbf{y}_l\|^2)^{-1}}.
    \label{eq:qij}
\end{equation}
The heavy tail of this kernel allows moderate distances in $\mathbb{R}^D$ to be
represented by larger distances in the embedding, which alleviates the crowding problem
(Appendix~\ref{app:perplexity}).

\subsection{Cost function and gradient}
\label{sec:gradient}

The embedding is computed by minimizing the Kullback--Leibler divergence
\begin{equation}
    C = \mathrm{KL}(P \| Q) = \sum_{i,j} p_{ij} \log \frac{p_{ij}}{q_{ij}}.
    \label{eq:cost}
\end{equation}
The gradient of $C$ with respect to $\mathbf{y}_i$
is
\begin{equation}
    \frac{\partial C}{\partial \mathbf{y}_i}
        = 4\sum_j (p_{ij} - q_{ij})\,(\mathbf{y}_i - \mathbf{y}_j)\,(1 + \|\mathbf{y}_i - \mathbf{y}_j\|^2)^{-1},
    \label{eq:gradient}
\end{equation}
and it splits into two terms, which, following common usage, we call the attractive and
repulsive forces,
\begin{align}
    \mathbf{F}_i^{\mathrm{attr}} &= 4\sum_j p_{ij}\,(\mathbf{y}_i - \mathbf{y}_j)\,(1 + \|\mathbf{y}_i - \mathbf{y}_j\|^2)^{-1},
    \label{eq:Fattr} \\
    \mathbf{F}_i^{\mathrm{rep}}  &= -4\sum_j q_{ij}\,(\mathbf{y}_i - \mathbf{y}_j)\,(1 + \|\mathbf{y}_i - \mathbf{y}_j\|^2)^{-1}.
    \label{eq:Frep}
\end{align}
Since $P$ is sparse, the attractive forces cost $O(Nk)$ in total. The repulsive forces sum
over all $N$ points and dominate the cost.

\subsection{Optimization procedure}

The embedding is optimized by gradient descent with momentum. The first iterations use
\textit{early exaggeration}, in which all $p_{ij}$ are multiplied by a constant factor, so
that the clusters form and separate before the fine structure of the embedding is resolved.
Practical implementations also use per-coordinate adaptive gains and a learning rate that
depends on $N$. These choices are standard but differ between packages. The learning rate,
in particular, determines whether a timing comparison measures the same amount of
optimization in each library. Appendix~\ref{app:pipeline} gives the update rule and the
schedule used in this paper.

\paragraph{Computational bottleneck.}
With a sparse $P$, the attractive forces cost $O(Nk)$ per iteration and the update $O(Nd)$,
and the approximate neighbor search is a one-time cost of $O(NkD)$
(Table~\ref{tab:naive_complexity}). The repulsive forces require the dense matrix $Q$ and
cost $O(N^2)$ per iteration; they are the target of every acceleration method, including
ours.

\section{Method: \texttt{h2-tsne}}
\label{sec:reform}

In this section, we write the repulsive forces of t-SNE as matrix-vector products with one
kernel matrix, compute these products with an $\mathcal{H}^2$ matrix, and describe how the
construction of the $\mathcal{H}^2$ matrix is amortized over iterations.

\subsection{Repulsive forces as kernel matrix-vector products}
\label{sec:reform_sub}

Substituting $q_{ij}$ from \eqref{eq:qij} into \eqref{eq:Frep} gives
\begin{equation}
    \mathbf{F}_i^{\mathrm{rep}} = -\frac{4}{Z}\sum_j (1 + \|\mathbf{y}_i - \mathbf{y}_j\|^2)^{-2}(\mathbf{y}_i - \mathbf{y}_j),
    \quad Z = \sum_{k \neq l}(1 + \|\mathbf{y}_k - \mathbf{y}_l\|^2)^{-1}.
\end{equation}
Let $W \in \mathbb{R}^{N \times N}$ denote the kernel matrix with entries
\begin{equation}
    w_{ij} = \begin{cases}
        (1 + \|\mathbf{y}_i - \mathbf{y}_j\|^2)^{-2} & i \neq j, \\
        0 & i = j.
    \end{cases}
    \label{eq:kernel}
\end{equation}
The zero diagonal excludes self-interactions and is consistent with the convention
$p_{ii} = q_{ii} = 0$ of t-SNE, which follows from the restrictions $k \neq i$ and
$k \neq l$ in the normalizations of $p_{j|i}$ and $q_{ij}$. The repulsive force in
coordinate $\ell \in \{1,\ldots,d\}$ is then
\begin{equation}
    F_i^{\mathrm{rep},(\ell)} = -\frac{4}{Z}
        \Bigl[y_i^{(\ell)}\underbrace{\sum_j w_{ij}}_{s_i}
              - \underbrace{\sum_j w_{ij}\,y_j^{(\ell)}}_{v_i^{(\ell)}}\Bigr].
    \label{eq:force_mv}
\end{equation}
Let $\mathbf{1} = (1,\ldots,1)^\top \in \mathbb{R}^N$ denote the all-ones vector and
$\mathbf{y}^{(\ell)} = (y_1^{(\ell)},\ldots,y_N^{(\ell)})^\top \in \mathbb{R}^N$ the vector
of the $\ell$-th coordinates of all embedding points. Then $\mathbf{s} = W\mathbf{1}$ and
$\mathbf{v}^{(\ell)} = W\mathbf{y}^{(\ell)}$, so the repulsive forces require $1 + d$
matrix-vector products with $W$: one for $\mathbf{s}$ and one for each coordinate.

\subsection{Computing the normalization constant}
\label{sec:Z}

The normalization constant $Z$ can be computed from $\mathbf{s}$ and $\mathbf{v}^{(\ell)}$
without additional matrix-vector products. Using the identity
$(1+r^2)^{-1} = (1+r^2)^{-2}(1+r^2)$ and expanding
$\|\mathbf{y}_i - \mathbf{y}_j\|^2 = \|\mathbf{y}_i\|^2 + \|\mathbf{y}_j\|^2 - 2\langle\mathbf{y}_i,\mathbf{y}_j\rangle$,
we obtain
\begin{align}
    Z &= \sum_{i \neq j}(1+\|\mathbf{y}_i-\mathbf{y}_j\|^2)^{-1}
       = \sum_{i \neq j} w_{ij}(1+\|\mathbf{y}_i-\mathbf{y}_j\|^2) \notag \\
      &= \sum_{i \neq j} w_{ij}
         + \sum_{i \neq j} w_{ij}\|\mathbf{y}_i\|^2
         + \sum_{i \neq j} w_{ij}\|\mathbf{y}_j\|^2
         - 2\sum_{i \neq j} w_{ij}\langle\mathbf{y}_i,\mathbf{y}_j\rangle \notag \\
      &= \sum_i s_i
         + 2\sum_i \|\mathbf{y}_i\|^2 s_i
         - 2\sum_\ell \sum_i y_i^{(\ell)} v_i^{(\ell)},
    \label{eq:Z}
\end{align}
where the last step uses the symmetry of $W$ to combine the two norm terms and
$\sum_{i,j} w_{ij}\langle\mathbf{y}_i,\mathbf{y}_j\rangle = \sum_\ell(\mathbf{y}^{(\ell)})^\top W\mathbf{y}^{(\ell)}
= \sum_\ell\sum_i y_i^{(\ell)} v_i^{(\ell)}$.
Given $\mathbf{s}$ and $\{\mathbf{v}^{(\ell)}\}$, each term costs $O(Nd)$. Like
$\mathbf{F}^{\mathrm{rep}}$, $Z$ is recomputed only when the $\mathcal{H}^2$ matrix is
rebuilt (Section~\ref{sec:reuse}).

\subsection{\texorpdfstring{$\mathcal{H}^2$}{H2} matrix representation of the t-SNE kernel}
\label{sec:h2rep}

H2Pack \cite{huang2021h2pack} is a shared-memory library for constructing and multiplying
$\mathcal{H}^2$ matrix \cite{hackbusch2002h2} representations of kernel matrices $K(X,X)$,
where $X \subset \mathbb{R}^2$ or $\mathbb{R}^3$ and the kernel is non-oscillatory and
translationally invariant, i.e., $k(\mathbf{x},\mathbf{y}) = k(\mathbf{x}-\mathbf{y})$. It
approximates the off-diagonal blocks of $K(X,X)$ by low-rank matrices with nested bases and
computes these approximations by the \textit{proxy point method} \cite{xing2020proxy}, a
hybrid analytic-algebraic method that does not form the kernel blocks explicitly.

The kernel $(1 + \|\mathbf{y}_i - \mathbf{y}_j\|^2)^{-2}$ is non-oscillatory and
translationally invariant, and it decays rapidly with distance, so its far-field blocks
have low numerical rank. At the tolerance $\varepsilon = 10^{-2}$ used for all
two-dimensional experiments, the mean rank of these blocks is about $8$ and the maximum $17$. For $d = 3$ the
rank is higher, and we use $\varepsilon = 3\cdot 10^{-2}$ (Appendix~\ref{app:threed}). Note that H2Pack requires 2D or 3D
point sets. It therefore applies to the embedding $Y$ but not to the affinity matrix $P$,
whose points lie in $\mathbb{R}^D$ with $D$ in the tens or hundreds. As in every
accelerated t-SNE, $P$ is instead sparsified by a neighbor search. The
partition tree, the admissibility condition, the proxy points and the two tolerances of the
construction are described in Appendix~\ref{app:h2detail}.

\subsection{Amortizing the \texorpdfstring{$\mathcal{H}^2$}{H2} construction by force reuse}
\label{sec:reuse}

Constructing the $\mathcal{H}^2$ matrix costs about as much as the fused product with all
$1+d$ vectors (Section~\ref{sec:breakdown}). The construction therefore has to be amortized
over $r$ iterations, and the way this is done determines whether the method is stable.

\paragraph{Reusing the matrix is unstable.}
A natural approach is to keep the
$\mathcal{H}^2$ matrix built at the last rebuild and multiply it by the current embedding,
on the assumption that a slightly outdated matrix introduces only a small approximation
error. This assumption is false. The entries of $W$ are functions of $Y$, so frozen weights
applied to separations that have since grown give a repulsion that increases with
distance, whereas the true repulsion decays like $\rho^{-3}$. The error is therefore not a
small perturbation but a positive feedback that accelerates the pairs that are already
separating fastest. On $250$K points with a rebuild every second
iteration, it increases the extent of the embedding from $223$ to $1594$ and the KL
divergence from $3.91$ to $4.12$. The derivation
is given in Appendix~\ref{app:stale}.

\paragraph{Reusing the force.}
Instead, we amortize the output of the $\mathcal{H}^2$ matrix rather than the matrix
itself. On a rebuild iteration $t_k$, we construct $W$ from the current $Y$, compute the
products, and store $Z$ and $\mathbf{F}^{\mathrm{rep}}$. On the following iterations, we add
the stored $\mathbf{F}^{\mathrm{rep}}$ to the gradient and perform no matrix-vector product.
The optimizer is thus gradient descent with a \textit{delayed} repulsive gradient: at
iteration $t$, the repulsive term is $-\nabla_{\mathrm{rep}} C(Y^{(t_k)})$, where
$t_k \le t$ is the last rebuild iteration. This delayed gradient is stable for two reasons.
First, the reused force is the exact repulsive force of an earlier embedding, so it decays
with separation like the true force and cannot grow with it. Second, its error is bounded
by the distance the embedding moves in $r$ iterations, which is small compared with the
unit length scale of the kernel. In our experiments, this delay causes no instability and
no measurable loss of quality at $r = 3$ (Appendix~\ref{sec:schedule}). As a result, the matrix-vector products are
needed only on rebuild iterations, and the repulsive cost per iteration is
$(c_{\mathrm{build}} + c_{\mathrm{mv}})\,N / r$ rather than
$c_{\mathrm{build}} N / r + c_{\mathrm{mv}} N$.

\paragraph{Rebuild schedule.}
The rebuild period is staged: every iteration for the first $20$ iterations, every $10$
iterations during the rest of early exaggeration, and every $r = 3$ iterations afterwards,
which gives $293$ rebuilds in $1{,}000$ iterations. The period $r = 3$ gives the same
embedding quality as FIt-SNE. Appendix~\ref{sec:schedule} gives the schedule and the measured
quality as a function of the period.

\subsection{Implementation choices}
\label{sec:cost}

The analysis above determines the asymptotic cost; the constant is set by implementation
choices, which are described with their measurements in Appendices~\ref{app:h2detail}
and~\ref{app:kernels}. Three matter most. First, the $1+d$ products are computed in a
single traversal of the $\mathcal{H}^2$ matrix rather than one traversal per product.
Second, the points are periodically renumbered in the leaf order of the partition tree, so
that the sparse attractive pass, which reads the coordinates of each point's neighbors,
accesses memory locally. Third, the attractive pass runs in single precision, with a relative force error of about $2$--$3\times10^{-5}$, far
below the tolerance of the repulsive forces. In
addition, the parameters of the $\mathcal{H}^2$ construction are tuned to the t-SNE kernel
(Appendix~\ref{app:h2detail}). None of these choices changes the embedding beyond the
tolerance already accepted for the repulsive forces. Together, they contribute more to the
measured performance than the change in asymptotic cost (Appendix~\ref{sec:round}).

\subsection{Complete algorithm}

Algorithm~\ref{alg:tsne_h2pack} summarizes \texttt{h2-tsne}. Lines 9--13 are executed only
on the $293$ rebuild iterations, and line 16 adds the stored repulsive force on every
iteration.

\begin{algorithm}
\caption{\texttt{h2-tsne}: t-SNE with $\mathcal{H}^2$ matrix-vector multiplication and force reuse}
\label{alg:tsne_h2pack}
\begin{algorithmic}[1]
\Require Data $X \in \mathbb{R}^{D \times N}$ or a $k$NN graph; perplexity $u$; iterations $T$;
exaggeration $\alpha_{\mathrm{EE}} = 12$ for $T_{\mathrm{EE}} = 250$ iterations;
$\eta = \max(N/12, 200)$; tolerance $\varepsilon$; rebuild periods $r$, $r_{\mathrm{EE}}$; leaf size $m$
\Ensure Low-dimensional embedding $Y \in \mathbb{R}^{d \times N}$
\State Compute the $k$NN graph of $X$ in $\mathbb{R}^D$ (NN-descent; exact below $10^4$ points) \Comment{$O(NkD)$}
\State Calibrate $P$ by bisection on $\beta_i = 1/2\sigma_i^2$ (Appendix~\ref{app:perplexity}); $P \gets (P + P^\top)/\!\sum(P + P^\top)$ \Comment{$O(Nk\log k)$}
\State $Y \sim \mathcal{N}(0, 10^{-8})$; \; $U \gets \mathbf{0}$; \; $g \gets \mathbf{1}$ \Comment{update and gains}
\State Build $\mathcal{H}^2(\widetilde{W})$ on $Y$: quadtree (octree for $d = 3$) with leaves of $\le m$ points, tolerance $\varepsilon$
\For{$t = 0$ to $T-1$}
    \State $\alpha_t \gets \alpha_{\mathrm{EE}}$ if $t < T_{\mathrm{EE}}$ else $1$; \quad $\mu_t \gets 0.5$ if $t < 250$ else $0.8$
    \State $r_t \gets 1$ if $t < 20$; \; $r_{\mathrm{EE}}$ if $20 \le t < T_{\mathrm{EE}}$; \; $r$ otherwise
    \If{$t \bmod r_t = 0$} \Comment{rebuild iteration}
        \State \textbf{if} $t > 0$ \textbf{then} rebuild $\mathcal{H}^2(\widetilde{W})$ on the current $Y$ \Comment{$O(N)$}
        \State $[\,\mathbf{s} \mid V\,] \gets \widetilde{W}\,[\,\mathbf{1} \mid Y\,]$ in one fused traversal, blocks evaluated on the fly \Comment{$O(N)$}
        \State $\mathbf{s} \gets \mathbf{s} - \mathbf{1}$; \quad $V \gets V - Y$ \Comment{remove the kernel diagonal, Remark~\ref{rem:diagonal}}
        \State Compute $Z$ by \eqref{eq:Z} with block-wise deterministic sums \Comment{$O(Nd)$}
        \State $F^{\mathrm{rep}} \gets -\tfrac{4}{Z}\,(Y \circ \mathbf{s} - V)$ \Comment{stored until the next rebuild}
    \EndIf
    \State $G_i \gets 4\alpha_t \sum_j p_{ij}(\mathbf{y}_i - \mathbf{y}_j)(1+\|\mathbf{y}_i-\mathbf{y}_j\|^2)^{-1}$ \Comment{attractive, $O(Nk)$}
    \State $G \gets G + F^{\mathrm{rep}}$ \Comment{reused on non-rebuild iterations}
    \State $g \gets g + 0.2$ where $\operatorname{sign}(U) \neq \operatorname{sign}(G)$, else $0.8\,g$; \; $g \gets \max(g, 0.01)$
    \State $U \gets \mu_t U - \eta\,(g \circ G)$; \quad $Y \gets Y + U$; \quad $Y \gets Y - \operatorname{mean}(Y)$ \Comment{$O(Nd)$}
\EndFor
\State \Return $Y$
\end{algorithmic}
\end{algorithm}

\subsection{Complexity}
\label{sec:complexity}

Table~\ref{tab:complexity} compares the cost of \texttt{h2-tsne} with the direct method,
Barnes--Hut and FIt-SNE. All accelerated methods treat the sparse attractive forces in the
same way, at $O(Nk)$ cost, and differ only in the repulsive forces.

\begin{table}[htbp]
\centering
\caption{Asymptotic complexity comparison. $N$: points; $k \approx 3\times\text{Perp}$:
sparse neighbors; $T$: iterations; $r$: $\mathcal{H}^2$ rebuild period ($r = 3$, and
$10$ during early exaggeration); $p$: interpolation order (FIt-SNE, typically $p = 3$);
$N_g$: FFT grid size, which grows with the embedding's extent and hence slowly with $N$.}
\label{tab:complexity}
\begin{tabular}{@{}lcccc@{}}
\toprule
Phase & direct & Barnes--Hut & FIt-SNE & \texttt{h2-tsne} \\
\midrule
$k$NN + sparse $P$ (init.) & $O(N^2D)$   & $O(NkD)$      & $O(NkD)$            & $O(NkD)$ \\
Struct.\ build (per iter.)& ---          & $O(N\log N)$  & $O(N_g\log N_g)$    & $O(N/r)$ \\
Attractive (per iter.)    & $O(Nk)$      & $O(Nk)$       & $O(Nk)$             & $O(Nk)$ \\
Repulsive (per iter.)     & $O(N^2)$     & $O(N\log N)$  & $O(pN + N_g\log N_g)$ & $O(N/r) + O(Nd)$ \\
\midrule
Per iteration             & $O(N^2)$     & $O(N\log N)$  & $O(N)$              & $O(N)$ \\
Total                     & $O(N^2T)$    & $O(NT\log N)$ & $O(NT)$             & $O(NT)$ \\
\bottomrule
\end{tabular}
\end{table}

The $O(N/r)$ entries of \texttt{h2-tsne} follow from force reuse
(Section~\ref{sec:reuse}): both the construction and the matrix-vector products are
performed only on rebuild iterations, and every iteration adds the stored force to the
gradient with $O(Nd)$ cost. FIt-SNE and \texttt{h2-tsne} both have $O(N)$ cost per
iteration, compared with $O(N\log N)$ for Barnes--Hut. They differ in the structure they
exploit: FIt-SNE exploits the Toeplitz structure of the kernel on a regular grid, whereas
\texttt{h2-tsne} exploits the low-rank structure of the off-diagonal blocks. Note that the
grid of FIt-SNE is sized by the bounding box of the embedding rather than by $N$, so its
constant changes with the problem size.

\section{Experiments}
\label{sec:benchmark}

We first compare \texttt{h2-tsne} with FIt-SNE and UMAP under a controlled
protocol in which all t-SNE codes optimize the same affinities, in two and three dimensions
(Section~\ref{sec:controlled}), and then with each library's default settings on a second
dataset (Section~\ref{sec:oob}).

\subsection{Setup}
\label{sec:setup}

\paragraph{Data.}
We use the 10x Genomics mouse brain atlas \cite{tenx2017brain} ($1{,}306{,}127$ cells,
reduced to $50$ principal components), subsampled to
$N \in \{50\text{K}, 100\text{K}, 250\text{K}, 500\text{K}, 1\text{M}\}$, with three repetitions on different random subsets. Section~\ref{sec:controlled} adds MNIST
\cite{lecun1998mnist} and Section~\ref{sec:oob} GloVe word vectors \cite{pennington2014glove} ($N = 1{,}183{,}514$).

\paragraph{Baselines.}
We compare with FIt-SNE \cite{linderman2019fitsne} (v1.2.1), the reference FFT-based
t-SNE implementation. In two dimensions it uses its FFT gradient; in three dimensions, its
Barnes--Hut gradient (Section~\ref{sec:threed}). In two dimensions we also run FIt-SNE's
Barnes--Hut gradient (default $\theta = 0.5$) on the same $P$: it is $13$--$28\times$ slower
than \texttt{h2-tsne} on one thread and $19$--$60\times$ on twelve, with a $1.5$--$4.9\%$
higher KL divergence. We also include UMAP \cite{mcinnes2018umap,mcinnes2018umapsoftware}
(v0.5.11) as a separate reference for speed. It is the most widely used alternative to t-SNE
for large-scale visualization, but it optimizes a different objective with negative
sampling, so it is not part of the quality-matched comparison.

\paragraph{Protocol.}
To compare optimizers rather than front ends, all t-SNE codes receive the same
PyNNDescent $k$NN graph ($k = 90$, perplexity $30$) and optimize bit-identical affinities
$P$, so they differ only in how the gradient is computed. UMAP uses its default $k = 15$
graph, built by the same code; as in \cite{kobak2021initialization}, each
method keeps its default neighborhood size. This graph is six times sparser than the
$k = 90$ graph of t-SNE, so UMAP's attractive work per iteration is correspondingly smaller. Every run performs exactly $1{,}000$ iterations, with early
exaggeration $12$ for the first $250$; \texttt{h2-tsne} uses $\varepsilon = 10^{-2}$
($3\cdot10^{-2}$ for $d = 3$) and $r = 3$. Each library keeps its own automatic learning-rate rule, so the comparison is
\emph{quality-matched} rather than identically configured (Appendix~\ref{app:protocol}).

\paragraph{Quality metrics.}
Self-reported KL divergences are not comparable across libraries, since each uses its own
$P$ and its own estimate of $Z$. We therefore score every embedding against one common
perplexity-$30$ affinity matrix built from the shared graph. Using
$q_{ij} = (1 + \|\mathbf{y}_i-\mathbf{y}_j\|^2)^{-1}/Z$ and $\sum_{ij} p_{ij} = 1$,
\begin{equation}
    \mathrm{KL}(P\|Q) = \sum_{ij} p_{ij}\log p_{ij}
      + \sum_{ij} p_{ij}\log\bigl(1 + \|\mathbf{y}_i-\mathbf{y}_j\|^2\bigr) + \log Z,
    \label{eq:common_kl}
\end{equation}
where the sums run over the nonzeros of $P$ and $Z$ is estimated from $1{,}000$ random
anchor rows. We also report the \emph{$k$NN preservation} at $k = 10$: the fraction of each
point's ten nearest high-dimensional neighbors that are among its ten nearest neighbors in
the embedding, averaged over $5{,}000$ query points. Both metrics use the same seeds and
subsamples for every method, so differences between methods are paired. We call the embeddings of
\texttt{h2-tsne} and FIt-SNE \emph{matched} if each is within $3\%$ in KL and $0.015$ in $k$NN
preservation of the better of the two.

\paragraph{Hardware.}
All timings are on an Apple M5 Max ($12$ performance and $6$ efficiency cores, $36$ GB) with
$1$, $4$, $8$ and $12$ threads. Software versions and
the full protocol are given in Appendix~\ref{app:protocol}.

\subsection{Controlled comparison}
\label{sec:controlled}

\paragraph{Speed at matched quality.}
\label{sec:quality}

Table~\ref{tab:headline} and Figure~\ref{fig:opt_time} report the optimization time, i.e.,
the $1{,}000$ iterations with the shared neighbor search excluded, and
Table~\ref{tab:quality_main} the embedding quality. \texttt{h2-tsne} is faster than FIt-SNE
at every size and thread count: $2.1$--$4.0\times$ on one thread and $4.7$--$11.6\times$ on
twelve. UMAP, which optimizes a different
objective, is also $1.4$--$4.4\times$ slower than \texttt{h2-tsne} in the optimization phase,
though its cheaper $k = 15$ neighbor search keeps its end-to-end time competitive.

\begin{table}[htbp]
\centering
\small
\caption{Optimization time (in seconds, $1{,}000$ iterations) on one to twelve threads, and its
ratio to that of \texttt{h2-tsne}. FIt-SNE runs its FFT gradient and, separately, its
Barnes--Hut (BH) gradient; all t-SNE codes optimize the same $P$, and UMAP
optimizes a different objective. Mean $\pm$ sample standard deviation over three
repetitions.}
\label{tab:headline}
\begin{tabular}{l|rrrr|rr}
\toprule
& \multicolumn{4}{c|}{optimization time (sec.)} & \multicolumn{2}{c}{ratio to \texttt{h2-tsne}} \\
& & \multicolumn{2}{c}{FIt-SNE} & & \multicolumn{2}{c}{FIt-SNE} \\
$N$ & \texttt{h2-tsne} & FFT & BH & UMAP & FFT & BH \\
\midrule
\multicolumn{7}{l}{\textit{1 thread}} \\
50K & 8.2 $\pm$ 0.1 & 32.7 $\pm$ 2.6 & 110.0 $\pm$ 6.5 & 16.5 $\pm$ 0.3 & 4.0$\times$ & 13.4$\times$ \\
100K & 18.2 $\pm$ 1.2 & 48.7 $\pm$ 1.9 & 272.3 $\pm$ 11.7 & 33.2 $\pm$ 1.0 & 2.7$\times$ & 15.0$\times$ \\
250K & 42.2 $\pm$ 0.1 & 96.8 $\pm$ 1.4 & 823.7 $\pm$ 8.7 & 81.0 $\pm$ 1.9 & 2.3$\times$ & 19.5$\times$ \\
500K & 85.0 $\pm$ 2.1 & 178.5 $\pm$ 3.0 & 1964.6 $\pm$ 74.6 & 174.3 $\pm$ 5.4 & 2.1$\times$ & 23.1$\times$ \\
1M & 169.3 $\pm$ 5.4 & 368.6 $\pm$ 13.7 & 4655.7 $\pm$ 157.9 & 398.3 $\pm$ 5.5 & 2.2$\times$ & 27.5$\times$ \\
\midrule
\multicolumn{7}{l}{\textit{4 threads}} \\
50K & 2.7 $\pm$ 0.1 & 26.4 $\pm$ 3.8 & 50.5 $\pm$ 3.2 & 5.0 $\pm$ 0.1 & 9.7$\times$ & 18.5$\times$ \\
100K & 5.4 $\pm$ 0.1 & 31.6 $\pm$ 0.8 & 123.4 $\pm$ 5.3 & 10.4 $\pm$ 0.2 & 5.8$\times$ & 22.9$\times$ \\
250K & 14.0 $\pm$ 0.2 & 54.4 $\pm$ 1.0 & 383.0 $\pm$ 2.5 & 25.5 $\pm$ 0.6 & 3.9$\times$ & 27.4$\times$ \\
500K & 27.5 $\pm$ 0.7 & 90.2 $\pm$ 3.3 & 918.2 $\pm$ 35.4 & 59.8 $\pm$ 0.3 & 3.3$\times$ & 33.4$\times$ \\
1M & 56.4 $\pm$ 1.2 & 162.1 $\pm$ 3.8 & 2193.4 $\pm$ 64.1 & 156.3 $\pm$ 1.0 & 2.9$\times$ & 38.9$\times$ \\
\midrule
\multicolumn{7}{l}{\textit{8 threads}} \\
50K & 2.2 $\pm$ 0.1 & 25.6 $\pm$ 3.7 & 43.8 $\pm$ 1.5 & 3.8 $\pm$ 0.1 & 11.4$\times$ & 19.5$\times$ \\
100K & 4.0 $\pm$ 0.4 & 32.2 $\pm$ 1.3 & 108.0 $\pm$ 4.4 & 7.9 $\pm$ 0.1 & 8.1$\times$ & 27.1$\times$ \\
250K & 9.4 $\pm$ 0.8 & 48.4 $\pm$ 4.0 & 330.8 $\pm$ 6.3 & 19.1 $\pm$ 0.4 & 5.2$\times$ & 35.3$\times$ \\
500K & 18.0 $\pm$ 0.6 & 78.5 $\pm$ 4.1 & 791.2 $\pm$ 29.0 & 46.7 $\pm$ 0.4 & 4.3$\times$ & 43.8$\times$ \\
1M & 36.4 $\pm$ 1.0 & 138.5 $\pm$ 5.2 & 1881.7 $\pm$ 96.5 & 130.7 $\pm$ 0.5 & 3.8$\times$ & 51.8$\times$ \\
\midrule
\multicolumn{7}{l}{\textit{12 threads}} \\
50K & 2.2 $\pm$ 0.1 & 25.1 $\pm$ 3.1 & 40.2 $\pm$ 1.7 & 3.0 $\pm$ 0.0 & 11.6$\times$ & 18.5$\times$ \\
100K & 3.5 $\pm$ 0.2 & 30.1 $\pm$ 0.9 & 97.8 $\pm$ 2.8 & 6.6 $\pm$ 0.1 & 8.6$\times$ & 27.9$\times$ \\
250K & 7.7 $\pm$ 0.5 & 45.3 $\pm$ 2.4 & 303.5 $\pm$ 4.3 & 16.2 $\pm$ 0.2 & 5.9$\times$ & 39.5$\times$ \\
500K & 14.9 $\pm$ 0.8 & 74.7 $\pm$ 4.2 & 720.9 $\pm$ 33.7 & 42.1 $\pm$ 1.7 & 5.0$\times$ & 48.4$\times$ \\
1M & 27.7 $\pm$ 0.1 & 130.8 $\pm$ 0.1 & 1662.4 $\pm$ 43.0 & 120.7 $\pm$ 0.3 & 4.7$\times$ & 59.9$\times$ \\
\bottomrule
\end{tabular}
\end{table}

\begin{table}[htbp]
\centering
\footnotesize
\setlength{\tabcolsep}{3pt}
\caption{Embedding quality on one thread against one common perplexity-$30$ $P$. ``KL'' is
$\mathrm{KL}(P\|Q)$ (lower is better; mean $\pm$ sample standard deviation over
repetitions) and ``pres.'' the $k$NN preservation at $k = 10$ (higher is better). The
values for four, eight and twelve threads are nearly identical (Table~\ref{tab:quality}).
UMAP optimizes a different objective and is shown for reference only.}
\label{tab:quality_main}
\begin{tabular}{l|cr|cr|cr|cr}
\toprule
& \multicolumn{2}{c|}{\texttt{h2-tsne}} & \multicolumn{2}{c|}{FIt-SNE (FFT)} & \multicolumn{2}{c|}{FIt-SNE (BH)} & \multicolumn{2}{c}{UMAP (ref.)} \\
$N$ & KL & pres. & KL & pres. & KL & pres. & KL & pres. \\
\midrule
\multicolumn{9}{l}{\textit{1 thread}} \\
50K & 2.775 $\pm$ 0.012 & 0.301 & 2.754 $\pm$ 0.010 & 0.302 & 2.901 $\pm$ 0.012 & 0.276 & 4.660 $\pm$ 0.030 & 0.106 \\
100K & 3.267 $\pm$ 0.009 & 0.259 & 3.252 $\pm$ 0.010 & 0.262 & 3.387 $\pm$ 0.033 & 0.233 & 5.265 $\pm$ 0.021 & 0.076 \\
250K & 3.948 $\pm$ 0.003 & 0.200 & 3.921 $\pm$ 0.004 & 0.204 & 4.035 $\pm$ 0.013 & 0.177 & 6.078 $\pm$ 0.004 & 0.048 \\
500K & 4.493 $\pm$ 0.006 & 0.154 & 4.470 $\pm$ 0.010 & 0.156 & 4.562 $\pm$ 0.014 & 0.136 & 6.705 $\pm$ 0.012 & 0.033 \\
1M & 5.033 $\pm$ 0.015 & 0.113 & 5.022 $\pm$ 0.004 & 0.114 & 5.122 $\pm$ 0.008 & 0.097 & 7.324 $\pm$ 0.016 & 0.023 \\
\bottomrule
\end{tabular}
\end{table}

The speedup comes at matched quality. The KL divergence of \texttt{h2-tsne} is
$0.13$--$0.78\%$ higher than FIt-SNE's, a small but systematic difference, and its $k$NN
preservation is within $0.004$. FIt-SNE's Barnes--Hut gradient ends at a $1.5$--$4.5\%$ higher
KL divergence and an $8$--$15\%$ lower $k$NN preservation than \texttt{h2-tsne}. All twenty combinations of size and thread count pass the matching
criterion on the means. Full results for all thread counts are in
Appendix~\ref{app:full2d}.

\paragraph{Scaling with problem size and threads.}
\label{sec:q2}
The optimization time of \texttt{h2-tsne} grows linearly with $N$. On one thread, the fitted
exponent of $\log t$ against $\log N$ is $1.00$ over both $50$K--$1$M and
$250$K--$1$M, with $t_{1\text{M}}/t_{250\text{K}} = 4.01$ against the ideal $4.00$
(Table~\ref{tab:slopes}); equivalently, the time per point stays at $0.164$--$0.182$\,ms
across a factor of twenty in $N$. The $\mathcal{H}^2$ construction scales slightly
sublinearly ($0.88$--$0.94$ over all thread counts) and the matrix-vector product linearly ($0.99$--$1.02$ on one
thread). The sparse attractive pass, which every t-SNE code performs, is mildly superlinear
($1.06$--$1.18$ on one to eight threads) because its memory accesses stop fitting in cache,
and is likely to set the scaling at much larger $N$. FIt-SNE's fitted exponent is below one
($0.55$--$0.81$ over the full range), because costs that do not depend on $N$ dominate at
small sizes. On twelve threads, the optimization of \texttt{h2-tsne} runs
$5.2$--$6.1\times$ faster than on one thread for $N \ge 100$K (Table~\ref{tab:threads});
the $\mathcal{H}^2$ construction is the least scalable phase ($4.8$--$5.0\times$) because
of remaining serial work.

\paragraph{Where the time goes.}
\label{sec:breakdown}
Within the optimization, the $\mathcal{H}^2$ construction takes $31$--$43\%$ of the time of
\texttt{h2-tsne}, the matrix-vector product $30$--$37\%$, and the sparse attractive pass,
which every t-SNE implementation pays, $20$--$35\%$ (Table~\ref{tab:breakdown}). Over a
whole run, the bottleneck has moved to the front end. Including each library's own neighbor
search and affinity construction (Table~\ref{tab:end_to_end_compact} and
Figure~\ref{fig:time_breakdown}), the one-time front end takes $48$--$63\%$ of the
end-to-end time of \texttt{h2-tsne}, and the end-to-end speedup over FIt-SNE shrinks to
$1.5$--$2.0\times$ on one thread and $3.1$--$6.6\times$ on twelve. Further work on t-SNE at
this scale should therefore target approximate nearest-neighbor search. The price of the
speedup is memory: at $N = 1$M, the mean peak memory of \texttt{h2-tsne} is $11.8$--$13.7$ GB
against $9.0$--$10.8$ GB for FIt-SNE.

\paragraph{Three dimensions.}
\label{sec:threed}
Since FIt-SNE falls back to Barnes--Hut for $d = 3$ (Section~\ref{sec:setup}), the
comparison in three dimensions is with Barnes--Hut rather than FFT interpolation. Repeating the sweep with $d = 3$ and $\varepsilon = 3\cdot10^{-2}$
(Table~\ref{tab:opt_time_3d}; details in Appendix~\ref{app:threed}), \texttt{h2-tsne} is $2.9$--$5.1\times$ faster than FIt-SNE's
Barnes--Hut gradient on one thread and $9.4$--$15.6\times$ faster on twelve, while reaching
a $1.5$--$5.1\%$ lower KL divergence and a higher $k$NN preservation in every test. Since the optimization costs
$3.4$--$10.9\times$ more than in two dimensions, the front end falls to $13$--$22\%$ of the
end-to-end time, and the repulsive force is again the main cost. These results are weaker
evidence than the two-dimensional sweep: each test is a single run, and FIt-SNE's $1$M test was not run on one thread
(Appendix~\ref{app:threed}).

\begin{table}[htbp]
\centering
\small
\caption{Three-dimensional embeddings: optimization time (in seconds, $1{,}000$ iterations,
10x Mouse), its ratio to that of \texttt{h2-tsne}, and the $d = 2$ time of \texttt{h2-tsne}
for comparison. Single run per cell. FIt-SNE
has no FFT gradient beyond $d=2$ and runs its Barnes--Hut (BH) gradient here; its $1$M test
was not run on one thread. Quality is in Table~\ref{tab:quality_3d}.}
\label{tab:opt_time_3d}
\begin{tabular}{l|rrr|r|r}
\toprule
& \multicolumn{3}{c|}{optimization time (sec.)} & FIt-SNE / & $d=2$ time \\
$N$ & \texttt{h2-tsne} & FIt-SNE (BH) & UMAP & \texttt{h2-tsne} & of \texttt{h2-tsne} \\
\midrule
\multicolumn{6}{l}{\textit{1 thread}} \\
50K & 54.8 & 235.1 & 16.7 & 4.3$\times$ & 8.2 \\
100K & 178.6 & 521.8 & 33.3 & 2.9$\times$ & 18.2 \\
250K & 290.4 & 1470.3 & 80.3 & 5.1$\times$ & 42.2 \\
500K & 930.0 & 3395.3 & 175.7 & 3.7$\times$ & 85.0 \\
1M & 1273.1 & -- & 402.6 & -- & 169.3 \\
\midrule
\multicolumn{6}{l}{\textit{4 threads}} \\
50K & 16.4 & 102.6 & 5.3 & 6.3$\times$ & 2.7 \\
100K & 42.1 & 224.6 & 10.9 & 5.3$\times$ & 5.4 \\
250K & 82.9 & 673.3 & 25.7 & 8.1$\times$ & 14.0 \\
500K & 263.7 & 1517.9 & 63.0 & 5.8$\times$ & 27.5 \\
1M & 361.7 & 3541.2 & 160.2 & 9.8$\times$ & 56.4 \\
\midrule
\multicolumn{6}{l}{\textit{8 threads}} \\
50K & 9.1 & 80.1 & 4.0 & 8.8$\times$ & 2.2 \\
100K & 22.9 & 177.3 & 8.3 & 7.7$\times$ & 4.0 \\
250K & 51.8 & 509.3 & 18.7 & 9.8$\times$ & 9.4 \\
500K & 146.4 & 1145.7 & 49.8 & 7.8$\times$ & 18.0 \\
1M & 219.3 & 2866.0 & 131.9 & 13.1$\times$ & 36.4 \\
\midrule
\multicolumn{6}{l}{\textit{12 threads}} \\
50K & 7.4 & 72.1 & 3.2 & 9.8$\times$ & 2.2 \\
100K & 17.6 & 164.5 & 6.9 & 9.4$\times$ & 3.5 \\
250K & 36.9 & 502.0 & 15.6 & 13.6$\times$ & 7.7 \\
500K & 106.6 & 1001.0 & 42.9 & 9.4$\times$ & 14.9 \\
1M & 172.4 & 2689.1 & 120.0 & 15.6$\times$ & 27.7 \\
\bottomrule
\end{tabular}
\end{table}

\begin{figure}[htbp]
\centering
\includegraphics[width=\textwidth]{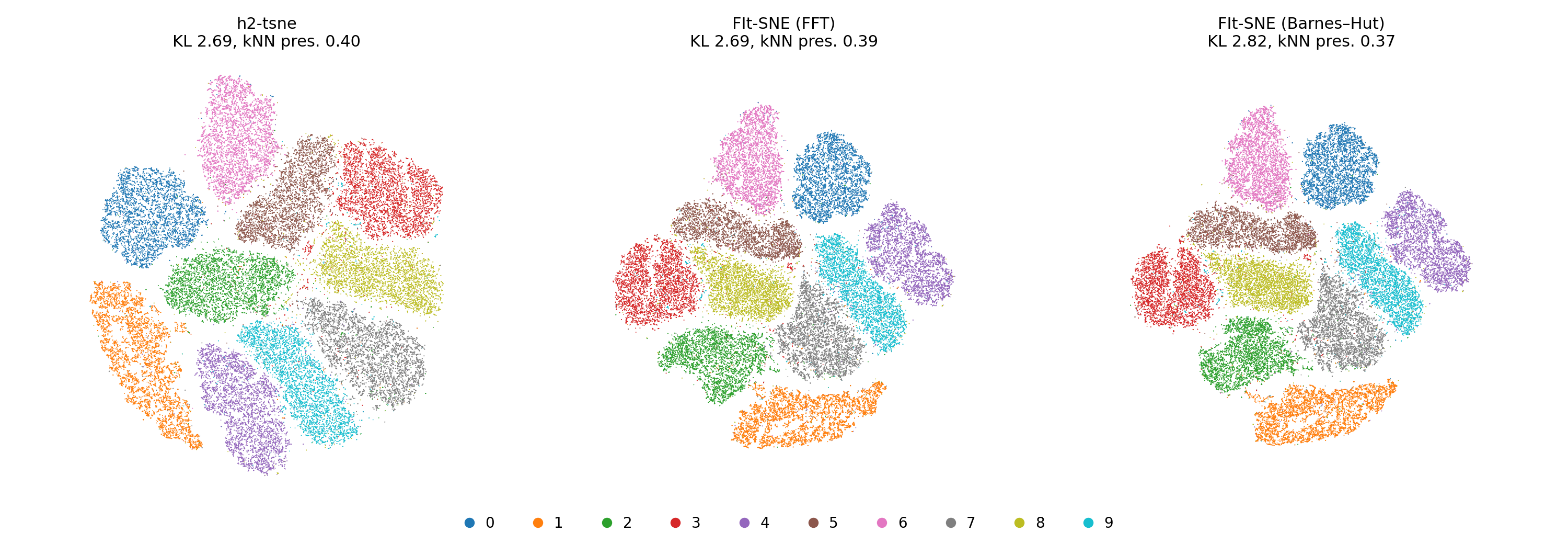}
\caption{Two-dimensional embeddings of MNIST ($N = 60{,}000$, twelve threads, one run on
the same $P$), colored by digit. Each title gives the KL divergence against the common
$P$ and the $k$NN preservation at $k = 10$.}
\label{fig:mnist}
\end{figure}

\paragraph{MNIST.}
As an additional check, we ran MNIST with $N = 60{,}000$ under the protocol of
Section~\ref{sec:setup} (three repetitions). On one thread, the optimization takes
$9.8$\,s for \texttt{h2-tsne} and $39.5$\,s for FIt-SNE (FFT);
on twelve threads, it takes $2.3$\,s for \texttt{h2-tsne} and $30.4$\,s for FIt-SNE, so
\texttt{h2-tsne} is $4.1\times$ and $13.0\times$ faster than FIt-SNE. On one thread, the KL
divergences against a common $P$ are $2.693$ and $2.696$, and the $k$NN preservations
$0.396$ and $0.394$. Both the ordering in time and the match in quality carry over.
Figure~\ref{fig:mnist} shows the embeddings of one run on twelve threads, together with
that of FIt-SNE's Barnes--Hut gradient ($48.5$\,s). The embeddings of \texttt{h2-tsne} and
FIt-SNE (FFT) separate the ten digits equally well; the Barnes--Hut embedding is more
compact, with a higher KL divergence and a lower $k$NN preservation.

\subsection{Default settings on GloVe}
\label{sec:oob}

All comparisons so far hold the input of the optimizer fixed. This isolates the gradient
computation but does not reflect what a user runs. As a complement, we ran
\texttt{h2-tsne} and FIt-SNE on GloVe word vectors with $N = 1{,}183{,}514$, each with its
own defaults (neighbor search, perplexity calibration, initialization and learning-rate
rule), imposing only the number of iterations. Table~\ref{tab:oob} lists the results.

\begin{table}[htbp]
\centering
\small
\caption{Out-of-the-box comparison on GloVe, $N = 1{,}183{,}514$, each library with its
own defaults and only the iteration count imposed. Quality is scored against a common
perplexity-$30$ $P$ as in Section~\ref{sec:setup}; ``pres.'' is the $k$NN preservation at
$k = 10$. The third row of each multi-thread group is a control: FIt-SNE given the neighbor
graph of \texttt{h2-tsne} as finished affinities. Single runs.}
\label{tab:oob}
\begin{tabular}{l|rrr|rr}
\toprule
& \multicolumn{3}{c|}{time (sec.)} & \multicolumn{2}{c}{quality} \\
library & $k$NN & optimize & total & KL & pres. \\
\midrule
\multicolumn{6}{l}{\textit{1 thread}} \\
\texttt{h2-tsne} & 548.5 & 211.4 & 788.4 & 5.939 & 0.150 \\
FIt-SNE & -- & 465.4 & 1261.0 & 6.226 & 0.125 \\
\midrule
\multicolumn{6}{l}{\textit{4 threads}} \\
\texttt{h2-tsne} & 167.6 & 75.3 & 259.9 & 5.937 & 0.150 \\
FIt-SNE & -- & 204.3 & 483.8 & 6.226 & 0.124 \\
FIt-SNE on \texttt{h2-tsne}'s graph & 174.0 & 202.4 & 393.7 & 5.939 & 0.148 \\
\midrule
\multicolumn{6}{l}{\textit{8 threads}} \\
\texttt{h2-tsne} & 98.2 & 46.9 & 158.6 & 5.932 & 0.149 \\
FIt-SNE & -- & 159.9 & 358.2 & 6.226 & 0.124 \\
FIt-SNE on \texttt{h2-tsne}'s graph & 102.6 & 158.5 & 278.0 & 5.934 & 0.150 \\
\midrule
\multicolumn{6}{l}{\textit{12 threads}} \\
\texttt{h2-tsne} & 75.5 & 38.2 & 126.1 & 5.936 & 0.150 \\
FIt-SNE & -- & 150.3 & 323.1 & 6.226 & 0.124 \\
FIt-SNE on \texttt{h2-tsne}'s graph & 77.8 & 156.8 & 251.2 & 5.944 & 0.149 \\
\bottomrule
\end{tabular}
\end{table}

End to end, \texttt{h2-tsne} is $1.6\times$ faster on one thread, $1.9\times$ on four,
$2.3\times$ on eight and $2.6\times$ on twelve threads, and its optimization is $2.2\times$,
$2.7\times$, $3.4\times$ and $3.9\times$ faster. Its final KL divergence is also
$4.6$--$4.7\%$ lower. This difference in quality, however, does not come from the
gradient. The control rows show that FIt-SNE reaches the same quality when it is given the
neighbor graph of \texttt{h2-tsne} as its affinities (KL $5.939$ against $5.937$ on four
threads, $5.934$ against $5.932$ on eight and $5.944$ against $5.936$ on twelve). The
difference comes from the neighbor search: against exact neighbors on $5{,}000$ queries,
the recall at $k = 90$ is $0.47$ for the default Annoy \cite{annoy} search of FIt-SNE and $0.89$ for
PyNNDescent. With default settings on this dataset, the choice of approximate neighbor search affects
the final embedding more than the choice of repulsive-force approximation. It also
confirms, from a different direction, the conclusion of Section~\ref{sec:controlled} that
the front end has become the dominant cost.

\section{Limitations}
\label{sec:limitations}

The comparison above has several limitations. All tests were run on one machine with one
operating system, an Apple M5 Max laptop whose scheduler, rather than the benchmark,
decides which cores run the threads. Its memory bandwidth is unusually high for a laptop,
which favors every bandwidth-bound phase, and the single-thread ratios may change on x86,
where FFTW and the interpolation of FIt-SNE may benefit more from wide vector units. Nothing
was measured on Linux or x86.

The optimizer settings are not identical across libraries (Section~\ref{sec:setup}), so the
comparison is quality-matched, which is a weaker but defensible claim. The quality of the
neighbor search is not part of the comparison. All t-SNE codes receive the same
approximate graph and the same $P$, and the $k$NN preservation metric uses this graph as
the ground truth, so an error in the graph counts as preserved for every method. The
quality metrics are estimates, with $Z$ computed from $1{,}000$ anchor rows and the
preservation from $5{,}000$ query points. The estimates are paired across methods, so the
comparisons are sound, but the absolute values have an unquantified sampling error.

The controlled sweep uses only the 10x Mouse dataset; GloVe (Section~\ref{sec:oob}) was run
only with default settings, and MNIST only at $60$K points. The rebuild
period $r = 3$ is a trade-off between speed and quality tuned on these datasets, and a
dataset whose embedding keeps changing late in the optimization may require $r = 2$. Every
cell has three repetitions. The spread over
repetitions (sample standard deviation divided by the mean) reaches $10\%$ for
\texttt{h2-tsne} at $100$K on eight threads and $15\%$ for FIt-SNE at $50$K on eight
threads, and the multi-thread tests at small sizes last only a few seconds and are the
noisiest. Finally, the $d = 3$ sweep is preliminary, for the reasons given in
Section~\ref{sec:threed}.

\section{Conclusion}

We presented \texttt{h2-tsne}, which casts the t-SNE repulsive force as $1+d$ products with
one kernel matrix and evaluates them in $O(N)$ time with $\mathcal{H}^2$ matrices. The key to
making this practical is to amortize the expensive $\mathcal{H}^2$ construction by reusing
the force rather than the matrix, which is stable where the natural alternative is not. At
matched quality, \texttt{h2-tsne} is several times faster than FFT-based t-SNE in two
dimensions, and its advantage grows in three dimensions, where the FFT-based packages fall
back to Barnes--Hut. A consequence is that, in two dimensions, the repulsive force is no longer the
bottleneck of t-SNE: approximate nearest-neighbor search now takes about half or more of the
end-to-end time and is the natural next target. More broadly, the instability of reusing the
matrix applies to any representation of $W$ whose entries depend on the embedding, so the
force-reuse strategy is relevant to other fast summation schemes for t-SNE as well. Finally,
we expect the matrix-vector structure of \texttt{h2-tsne} to map well to GPUs, but we have
not measured this.

\bibliographystyle{alpha}
\bibliography{sample}

\appendix

\section{Perplexity and adaptive bandwidth}
\label{app:perplexity}

This appendix recalls the motivation of t-SNE and the calibration of the bandwidths
$\sigma_i$. Except for Remark~\ref{rem:clamp}, the material is standard.

\subsection{The crowding problem and the \texorpdfstring{Student-$t$}{Student-t} kernel}

The main difficulty in embedding high-dimensional data in two or three dimensions is the
\textit{crowding problem}. A point in $\mathbb{R}^D$ can have many neighbors at moderate
distances, but $\mathbb{R}^2$ has too little room to place all of them faithfully: the
area available at radius $r$ grows like $r$ in two dimensions, whereas in $D$ dimensions it
grows like $r^{D-1}$. An embedding that preserves the positions of the nearest neighbors
therefore forces the moderately close neighbors inward, and distinct clusters collapse into
a single mass.

t-SNE addresses this problem with an asymmetric objective. In high dimensions, distances
concentrate, and the distinction between close and moderately distant points carries little
information. What carries information is which points are local neighbors. t-SNE therefore
preserves local neighborhoods and allows moderately distant points to be placed much
farther apart in the embedding than their original distances suggest. The
Kullback--Leibler divergence \eqref{eq:cost} enforces this asymmetry: placing two true
neighbors far apart, a large $p_{ij}$ with a small $q_{ij}$, is penalized much more than
placing two non-neighbors close together. This sacrifice of global distance fidelity creates
the space between clusters that makes the visualization interpretable, but it also means
that the distances between clusters in a t-SNE plot should not be interpreted literally.

The main difference from its predecessor SNE \cite{hinton2002sne,maaten2008tsne} is the use of the
heavy-tailed Student $t$-distribution for $Q$ instead of a Gaussian. A Gaussian decays
rapidly, so a moderate separation in the embedding already incurs a large penalty, and
moderately distant points are forced to stay close; this reproduces the crowding problem in
the embedding itself. The heavy tail of the $t$-distribution assigns non-negligible
probability to large separations, so moderately close pairs can be placed far apart in
$\mathbb{R}^d$ without a large penalty.

\subsection{The distribution \texorpdfstring{$P_i$}{Pi}}

For each point $\mathbf{x}_i$, let
\[
    P_i = \bigl\{ p_{j|i} \bigr\}_{j \neq i}
\]
denote the conditional distribution of the probabilities that $\mathbf{x}_i$ selects each
other point as its neighbor. The distribution $P_i$ is the local view of the data from
$\mathbf{x}_i$: nearby points receive high probability, and distant points receive
probability near zero.

\subsection{Perplexity as the effective number of neighbors}

The \textit{perplexity} of $P_i$ is defined as
\[
    \operatorname{Perp}(P_i) = 2^{H(P_i)},
    \quad H(P_i) = -\sum_{j \neq i} p_{j|i} \log_2 p_{j|i}.
\]
It can be viewed as the effective number of neighbors of $\mathbf{x}_i$. For example, if
$P_i$ is the uniform distribution over exactly $k$ points, then
\[
    H(P_i) = \log_2 k \implies \operatorname{Perp}(P_i) = k.
\]
More generally, the perplexity measures the spread of $P_i$: a peaked distribution with one
dominant neighbor has a low perplexity, and a flat distribution with many equally probable
neighbors has a high perplexity.

\subsection{Entropy as the criterion for the bandwidth}

The bandwidth $\sigma_i$ determines the extent of the neighborhood of $\mathbf{x}_i$, and
its appropriate value depends on the local density: a small $\sigma_i$ is appropriate in
dense regions and a large $\sigma_i$ in sparse regions. Instead of specifying $\sigma_i$
directly, which would require knowing the local density, the user specifies a target
perplexity, and $\sigma_i$ is found by bisection so that $\operatorname{Perp}(P_i)$ matches
it. The Shannon entropy is a natural criterion for this search because (1) it is a smooth
and strictly monotone function of $\sigma_i$, so bisection converges reliably; (2) it
measures the effective spread of $P_i$ and not only the number of nonzero entries; and (3)
it does not depend on the labeling of the points. The result is an adaptive bandwidth:
points in dense regions receive a small $\sigma_i$ and points in sparse regions a large one,
so every point has about the same effective number of neighbors regardless of the local
density. As a result, t-SNE is robust across datasets with varying density.

\subsection{Implementation of the search}

Two details of the search are important in practice. First, the search is performed on the
precision $\beta_i = 1/2\sigma_i^2$ instead of $\sigma_i$, for which the entropy in nats has
the closed form
\begin{equation}
    H(P_i) = \log \sum_j e^{-\beta_i d_j}
             + \beta_i \frac{\sum_j d_j e^{-\beta_i d_j}}{\sum_j e^{-\beta_i d_j}},
    \qquad d_j = \|\mathbf{x}_i - \mathbf{x}_j\|^2,
    \label{eq:entropy_beta}
\end{equation}
and the target value is $\log(\text{Perplexity})$. The bracket is enlarged by repeated
doubling or halving while one side is unbounded, and the bisection stops at a tolerance of
$10^{-5}$ or after $200$ steps. Second, the squared distances of each row are shifted by
their minimum before the exponentials are evaluated. This shift does not change $p_{j|i}$,
since it cancels between the numerator and the denominator, and it ensures that the nearest
neighbor contributes $e^0 = 1$, so the row can never underflow to zero. The following remark
shows that the second detail is necessary.

\begin{remark}[A uniform $P$ from an exponent clamp]
\label{rem:clamp}
Clamping the exponent of $\exp(-d^2/2\sigma^2)$ at, e.g., $-700$ to avoid underflow is a
common safeguard, but it is unsafe. Suppose that the input is in raw units, for example
MNIST with pixel values in $0$--$255$, whose squared $k$NN distances are of order $10^6$,
and that the bisection starts at $\sigma = 1$. Then all $k$ neighbors saturate the clamp,
the row is exactly uniform, and its perplexity equals $k$. Since this perplexity is too
high, the search decreases $\sigma$, which keeps every term clamped. The bisection never
leaves this state, and the computed $P$ has $p_{j|i} = 1/k$ in every row, i.e., an
effective perplexity of $k = 90$ instead of the requested $30$. The failure is silent:
nothing in the output indicates it, and data with small distances, such as PCA-reduced
coordinates, do not exhibit it at all. The min-shifted formulation
\eqref{eq:entropy_beta} makes the clamp unnecessary and makes the calibration invariant to
the scale of the input.
\end{remark}

\subsection{Practical values}

Typical perplexity values range from $5$ to $50$. Only the $k \approx 3 \times
\text{Perplexity}$ nearest neighbors of each point contribute significant probability mass
to $P_i$, so the joint matrix $P$ can be stored as a sparse matrix with $O(Nk)$ nonzeros.
All experiments in this paper use perplexity $30$ and therefore $k = 90$.

\section{The t-SNE pipeline used in this paper}
\label{app:pipeline}

This appendix records the standard choices around the acceleration of
Section~\ref{sec:reform}, so that the experiments of Section~\ref{sec:benchmark} are
reproducible and the choices shared with the reference implementations are clear. None of
these choices is new, and only the learning rate materially affects the interpretation of
the timings.

\subsection{Approximate neighbor search}

The sparse affinity matrix $P$ is computed from a $k$NN graph with $k = 90$. We use
nearest-neighbor descent \cite{dong2011nndescent} as implemented in PyNNDescent
\cite{pynndescent}, which refines an initial graph built from random-projection trees using the neighbors of
neighbors.
UMAP uses the same search. In Section~\ref{sec:benchmark}, a single PyNNDescent graph is
shared by the t-SNE libraries, so that the comparison is of optimizers rather than of neighbor
searches.

Approximate search is not always the right choice. At $k = 90$ and small $N$, the graph
computed by NN-descent is inaccurate enough to degrade the embedding measurably, so the
implementation uses exact brute-force search below $10{,}000$ points, where the $O(N^2D)$
cost is small. The experiments of Section~\ref{sec:benchmark} start at $N = 50{,}000$ and
therefore use only approximate search.

\subsection{Optimization schedule}

The embedding is updated by gradient descent with momentum,
\begin{equation}
    Y^{(t)} = Y^{(t-1)} - \eta\,\frac{\partial C}{\partial Y}
              + \alpha(t)\bigl(Y^{(t-1)} - Y^{(t-2)}\bigr),
\end{equation}
where $\eta$ is the learning rate and $\alpha(t)$ the momentum coefficient. The schedule of
\texttt{h2-tsne} follows the reference implementations: $T = 1{,}000$ iterations; early
exaggeration $\alpha_{\mathrm{EE}} = 12$ for the first $250$ iterations and $1$
afterwards; momentum $0.5$ for the first $250$ iterations and $0.8$ afterwards;
per-coordinate adaptive gains, increased by $0.2$ when the gradient and the accumulated
update differ in sign and multiplied by $0.8$ otherwise, with a lower bound of $0.01$; no
gradient clipping (FIt-SNE clips, Appendix~\ref{app:protocol}); and re-centering of the embedding at the origin at every iteration. The
initial embedding is Gaussian with standard deviation $10^{-4}$. Convergence-based early
stopping is disabled in every library, so all runs perform exactly $1{,}000$ iterations.

\subsection{Learning rate}

The historical default $\eta = 200$ is far too small for large $N$. The number of
iterations needed for convergence grows with $N$, so at fixed $\eta$ and $T$ a large
embedding is stopped early. Belkina et al.\ \cite{belkina2019automated} and Kobak and
Berens \cite{kobak2019art} propose $\eta = N/\alpha_{\mathrm{EE}}$ instead, and both
t-SNE packages compared in Section~\ref{sec:benchmark} use a form of this rule as their
automatic default. We use $\eta = \max(N/12,\,200)$, constant throughout the run.

This choice is essential for a fair timing comparison. On $250$K points, $\eta = 200$ ends
at a KL divergence of $4.60$ and a $k$NN preservation of $0.10$, compared
with $3.94$ and $0.20$ for $\eta = N/12$ after the same $1{,}000$ iterations, at the same cost per iteration. A timing
measured at $\eta = 200$ therefore corresponds to a much less converged embedding, and
comparing such timings across libraries compares different amounts of optimization. The
learning-rate rules of the libraries, and the gradient-scaling conventions that make their
nominal rates non-comparable, are discussed in Appendix~\ref{app:protocol}.

\subsection{Cost of a direct implementation}

Table~\ref{tab:naive_complexity} lists the cost of each phase of a direct t-SNE
implementation.

\begin{table}[htbp]
\centering
\caption{Cost of each phase of a direct t-SNE implementation. $N$: number of points;
$D$: input dimension; $k \approx 3\times\text{Perplexity}$: number of neighbors per point.}
\label{tab:naive_complexity}
\begin{tabular}{@{}lll@{}}
\toprule
Phase & complexity & notes \\
\midrule
High-dim.\ pairwise distances  & $O(N^2 D)$ & $O(NkD)$ with ANN search \\
Sparse $P$ matrix construction & $O(Nk\log k)$ & $k \approx 3\times\text{Perplexity}$ \\
Attractive forces (per iter.)  & $O(Nk)$    & Sparse \\
Repulsive forces (per iter.)   & $O(N^2)$   & Dominant cost \\
Embedding update (per iter.)   & $O(Nd)$    & Negligible \\
\midrule
Total per iteration            & $O(N^2)$   & \\
\bottomrule
\end{tabular}
\end{table}

\section{Comparison of repulsive-force approximations}
\label{app:approx}

This appendix expands the comparison of Section~\ref{sec:related}.

\subsection{Barnes--Hut and FFT-accelerated interpolation}

\paragraph{Barnes--Hut t-SNE.}
The Barnes--Hut approximation \cite{maaten2014bh} builds a quadtree (2D) or an octree (3D)
on the current embedding. For each point $\mathbf{y}_i$, the tree is traversed, and a cell
is summarized by its center of mass $\mathbf{y}_{\mathrm{cell}}$ if
$r_{\mathrm{cell}}/\|\mathbf{y}_i - \mathbf{y}_{\mathrm{cell}}\| < \theta$, where
$r_{\mathrm{cell}}$ is the length of the diagonal of the cell and typically $\theta = 0.5$. The tree is rebuilt at every iteration, and the cost is
$O(N\log N)$ per iteration. This was the standard method from 2014 until about 2019.

\paragraph{FIt-SNE.}
FIt-SNE \cite{linderman2019fitsne} interpolates the points onto a regular grid using $p$
equispaced Lagrange nodes per subinterval and evaluates the interactions between the grid
nodes with the FFT. Since the kernel $k(\mathbf{y}_i, \mathbf{y}_j)$ is translationally
invariant, the node-to-node interaction matrix is Toeplitz and its application is a
convolution, which costs $O(N_g \log N_g)$ with $N_g = (N_{\mathrm{int}} \cdot p)^d$ grid
nodes. The interpolation to and from the grid costs $O(p^d N)$, so for a fixed grid the
cost per iteration is $O(N)$.

The accuracy of FIt-SNE is controlled by two parameters, the interpolation order $p$
(default $p=3$) and the grid resolution $N_{\mathrm{int}} = \max(50,\,\lceil y_{\max} -
y_{\min} \rceil)$, which adapts to the bounding box of the current embedding. FIt-SNE
provides no direct error bound, and its defaults are tuned to match the accuracy of
Barnes--Hut at $\theta = 0.5$. Increasing $p$ is limited by the Runge phenomenon on
equispaced nodes, for which the t-SNE kernel $(1+r^2)^{-2}$ is a typical example, so a
higher accuracy requires a finer grid and therefore a larger FFT. In addition, the uniform
grid spends work on empty regions when outliers stretch the bounding box, and its size
grows as $N_g \propto N_{\mathrm{int}}^d$, which makes $d = 3$ considerably more expensive
than $d = 2$.

The adaptive grid also couples the cost of FIt-SNE to $N$. The extent of a t-SNE embedding
grows with the number of points; for FIt-SNE, the largest coordinate range grows from $206$
at $50$K points to $231$ at $1$M. Thus $N_{\mathrm{int}}$ and $N_g$ grow as well. The effect
is small over the range measured here. In Table~\ref{tab:slopes}, the fitted exponent of
the optimization time of FIt-SNE over $250$K--$1$M points is $0.96$ on one thread, compared
with $1.00$ for \texttt{h2-tsne}. On four, eight and twelve threads, its exponent is
$0.76$--$0.79$, because per-iteration costs that do not depend on $N$ pull it below one.
For the same reason, its exponent over the full range $50$K--$1$M is below one
($0.55$--$0.81$), so FIt-SNE should not be described as superlinear.

\subsection{Qualitative comparison}

Table~\ref{tab:method_compare} summarizes the main algorithmic differences between the
three accelerated methods.

\begin{table}[htbp]
\centering
\small
\caption{Qualitative comparison of accelerated t-SNE methods.}
\label{tab:method_compare}
\setlength{\tabcolsep}{4pt}
\begin{tabular}{@{}lccl@{}}
\toprule
Aspect                      & Barnes--Hut              & FIt-SNE                    & \texttt{h2-tsne} \\
\midrule
Exploited structure         & Geometric tree           & Toeplitz (FFT)             & Hierarchical low-rank \\
Repulsive complexity        & $O(N\log N)$             & $O(N)$                     & $O(N)$ \\
Accuracy control            & Angle $\theta$           & Order $p$ + grid $N_{\mathrm{int}}$ & Tolerance $\varepsilon$ \\
Block error control         & No (geometric)           & No (tuned to match BH)     & Per-block relative $\varepsilon$ \\
Struct.\ rebuild cost       & $O(N\log N)$ / iter      & $O(N_g\log N_g)$ / iter    & $O(N)$ every $r$ iters \\
Rebuild period              & Every iteration          & Every iteration            & $r = 3$ ($10$ during EE) \\
Requires uniform grid       & No                       & Yes                        & No \\
Sensitive to outliers       & No                       & Yes (bounding box)         & No \\
$d=3$ scaling penalty       & Moderate                 & Severe ($N_g \propto N_{\mathrm{int}}^3$) & Mild \\
Memory                      & $O(N)$                   & $O(N + N_g)$               & $O(N)$ \\
Parallelization             & Moderate (tree)          & Good (FFT)                 & OpenMP over tree nodes/blocks \\
\bottomrule
\end{tabular}
\end{table}

The accuracy rows of Table~\ref{tab:method_compare} should be interpreted with care. The
tolerance $\varepsilon$ controls the relative error of each low-rank block of $W$. It is
not a proven bound on the error of the resulting force, nor on the error of the final
embedding. What it provides is a single monotone parameter with a clear meaning, in place
of two interacting discretization parameters. The empirical comparison of embedding quality
in Section~\ref{sec:quality} is the relevant measure.
\section{\texorpdfstring{$\mathcal{H}^2$}{H2} construction, leaf size and rebuild schedule}
\label{app:h2detail}

This appendix gives the details of Sections~\ref{sec:h2rep}, \ref{sec:reuse}
and~\ref{sec:cost}.

\subsection{Construction parameters}

\paragraph{Construction.}
The points are organized in a partition tree obtained by recursively bisecting the root box
into $2^d$ equal children (a quadtree for $d = 2$) until each box contains at most $m$
points. Two boxes at the same level that are not adjacent are \textit{admissible}: the
kernel block between them is numerically low-rank and is represented by nested bases $U$
and coupling blocks $B$. The remaining pairs of adjacent leaf boxes form the dense near
field $D$. The basis $U_i$ of a box is computed by an interpolative decomposition (ID)
\cite{cheng2005compression}, i.e., a column-pivoted QR factorization with a relative-norm
stopping rule, of the kernel block between the points of the box and a set of
\textit{proxy points} around it. The proxy points depend only on the kernel, the
dimension, the target accuracy and the box size, not on the data. They are therefore
generated once for a range of box sizes and stored in a cache, from which all rebuilds and
all runs take them.

\paragraph{Complexity and accuracy.}
For a fixed target accuracy, the construction, the matrix-vector multiplication and the
storage of an $\mathcal{H}^2$ matrix all have $O(N)$ cost. The accuracy is controlled by a
relative tolerance $\varepsilon$ on the error of every low-rank block approximation. Note
that the implementation uses two tolerances: the user-specified $\varepsilon$, which is the
stopping rule of the ID and is $10^{-2}$ for $d = 2$ and $3\cdot10^{-2}$ for $d = 3$, and a
tolerance for selecting the proxy points, which is set to $\min(\varepsilon, 10^{-2})$, since
the ID never resolves the kernel more accurately than $\varepsilon$. Tightening the proxy
tolerance to $10^{-4}$ increases the construction time by $30$--$44\%$ and the optimization
time by $17$--$22\%$ at $250$K points, and lowers the KL divergence by $0.5\%$
(Table~\ref{tab:ablation}); the default keeps the cheaper setting, which already matches
the quality of FIt-SNE (Section~\ref{sec:quality}). At $\varepsilon = 10^{-2}$, the
far-field blocks of the t-SNE kernel have a mean rank of $7.7$--$8.7$ and a maximum rank
of $17$ for $N = 250$K--$1$M, which determines the cost balance of Appendix~\ref{sec:leaf}.

\begin{remark}[Removing the diagonal after the multiplication]
\label{rem:diagonal}
Setting the diagonal to zero inside the $\mathcal{H}^2$ matrix would require special
treatment of the dense near-field blocks. It is cheaper, and exact, to compress the full
kernel matrix $\widetilde{W}$, whose diagonal entries are
$\widetilde{w}_{ii} = (1 + 0)^{-2} = 1$, and to subtract the diagonal contribution from the
computed products, i.e., $s_i \gets s_i - 1$ and
$v_i^{(\ell)} \gets v_i^{(\ell)} - y_i^{(\ell)}$. The implementation uses this approach.
\end{remark}

\paragraph{Small point sets.}
For small point sets, the $\mathcal{H}^2$ matrix does not pay for its overhead, and its
assumptions may not hold. For $N < 2{,}000$, or whenever the partition tree has two or
fewer levels, the implementation uses the exact $O(N^2)$ sum. Small runs are therefore
exact, and the approximation analyzed here applies only where it is beneficial.

\subsection{Cost balance of the near and far field}
\label{sec:leaf}

We now give the cost balance that determines the leaf size. In two dimensions, a leaf box of
$m$ points has $9$ adjacent leaf boxes, including itself, so the near field costs about
$9m$ kernel entries per point. A box has about $27$ admissible boxes at its own level, each
contributing a coupling block of rank $r_{\mathrm{ff}}$, which costs about
$27 r_{\mathrm{ff}}^2 / m$ per point when spread over the $m$ points of the box. Balancing
the two costs gives $m^\star \sim \sqrt{3}\, r_{\mathrm{ff}}$, i.e., the optimal leaf size
scales with the rank rather than with the dimension alone.

The H2Pack default of $m = 200$ for $d = 2$ suits kernels of much higher rank, such as $50$
to $100$, for which $m^\star$ is close to it.
The t-SNE kernel at $\varepsilon = 10^{-2}$ has a mean rank of about $8$, and with
$m = 200$ the near field dominates the matrix-vector product: at $250$K points, the product
takes $39$--$59\%$ longer than with $m = 100$, and the optimization $11$--$20\%$ longer
(Table~\ref{tab:ablation}). Halving the leaf size halves the near-field work at unchanged
accuracy. Smaller leaves move the cost into the construction, which has more nodes to
compress: $m = 64$ is $4$--$9\%$ slower than $m = 100$ and $m = 40$ is $7$--$22\%$ slower,
with the construction $14$--$24\%$ and $28$--$54\%$ more expensive, respectively. The
optimum is therefore flat and above the idealized value
$\sqrt{3}\,r_{\mathrm{ff}} \approx 14$, because the estimate above does not include
per-block overheads. We use $m = 100$.

\paragraph{Near-field and far-field blocks are not stored.}
With force reuse, each $\mathcal{H}^2$ matrix is multiplied exactly once
(Section~\ref{sec:reuse}), so writing its $B$ and $D$ blocks to memory during the
construction and reading them back once is pure overhead. The implementation therefore uses
the just-in-time mode of H2Pack: only the nested bases $U$ and the skeleton indices are
stored, and each block is evaluated into a small per-thread buffer when it is applied. The
result is bit-identical to that with stored blocks. Evaluating a block costs about as much
as writing and reading it back, so the time changes little: with stored blocks, the
construction is $36$--$43\%$ more expensive and the product $19$--$34\%$ cheaper, and
the optimization is $5$--$12\%$ slower at $250$K points and $2$--$5\%$ slower at $500$K
(Table~\ref{tab:ablation}). The gain is in memory: at $500$K points, the peak resident
memory of the whole benchmark process decreases from $10.4$--$11.4$ to $8.8$--$9.4$ GB.

\subsection{Instability of reusing the matrix}
\label{app:stale}

This subsection supports the claim of Section~\ref{sec:reuse} that reusing the
$\mathcal{H}^2$ matrix across iterations is unstable, and that the instability is not an
approximation error and does not decrease with the tolerance $\varepsilon$.

Let $W^{\mathrm{old}}$ denote the matrix built at the embedding $Y^{\mathrm{old}}$ of the
last rebuild. Since the entries of $W$ are functions of $Y$, the product computed at a
later iteration is
\begin{equation}
    \mathbf{F}_i = -\frac{4}{Z}\sum_j w_{ij}^{\mathrm{old}}\,
                  (\mathbf{y}_i^{\mathrm{new}} - \mathbf{y}_j^{\mathrm{new}}),
    \label{eq:stale}
\end{equation}
which is not the repulsive force of any embedding. Consider a pair of points that were
adjacent at the rebuild, so that $w_{ij}^{\mathrm{old}} \approx 1$, and that have since
moved to distance $\rho$. Then \eqref{eq:stale} gives a repulsion that grows linearly in
$\rho$, whereas the true repulsion $(1+\rho^2)^{-2}\rho$ decays like $\rho^{-3}$. The error
is therefore not a small perturbation but a positive feedback that accelerates the pairs
that are already separating fastest: outliers move outward, and the extent of the
embedding grows rapidly. On $250$K points at $\eta = N/12$, even rebuilding every second
iteration gives a final embedding whose largest coordinate range is $1594$ instead of
$223$ with force reuse at the same period, and increases the KL divergence from $3.91$ to
$4.12$ (Table~\ref{tab:rebuild_freq}).

Two features of this failure made it hard to diagnose. First, it is invisible at a small
learning rate and a short rebuild period, which is the regime in which the method was first
developed. Second, it appears as an accuracy limit, namely a requirement to rebuild every
one or two iterations, rather than as an error, which makes the construction cost appear
impossible to amortize. Decreasing $\varepsilon$ does not help, because the approximated
quantity is already the wrong one.

\subsection{Rebuild schedule}
\label{sec:schedule}

The rebuild period is staged. For the first $20$ iterations, the $\mathcal{H}^2$ matrix is
rebuilt at every iteration, since the embedding changes quickly after the random
initialization. For the rest of early exaggeration (iterations $20$--$249$), it is rebuilt
every $r_{\mathrm{EE}} = 10$ iterations. With $P$ multiplied by $12$, the attractive term
dominates the gradient and the delay in the repulsive term has no visible effect:
rebuilding every $2$, $6$, $10$ or $20$ iterations during this phase gives the same final
KL divergence to within $0.2\%$ (Table~\ref{tab:rebuild_freq}). After early exaggeration, it is rebuilt every $r = 3$ iterations.
Over the default $1{,}000$ iterations, this gives $1 + 19 + 23 + 250 = 293$ rebuilds instead
of $1{,}000$.

Table~\ref{tab:rebuild_freq} shows the trade-off that determines $r = 3$. The quality
decreases smoothly with the rebuild period. With $r = 3$, the KL divergence is $0.6\%$
above that of FIt-SNE on the same subsample ($3.918$, $k$NN preservation $0.205$), within
the matching criterion of Section~\ref{sec:quality}. With $r = 2$, the quality is slightly
better than that of FIt-SNE at a $47$--$54\%$ higher cost, and rebuilding at every
iteration improves the KL divergence by a further $0.3\%$ at $2.6$--$2.8\times$ the cost
of $r = 3$. With $r = 4$, the KL divergence rises by $1.2\%$, and with $r = 6$ by $4\%$,
with a clearly lower $k$NN preservation.

\begin{table}[htbp]
\centering
\small
\caption{Rebuild strategy against embedding quality (10x Mouse, $N = 250$K, the subsample
of the first repetition, $\eta = N/12$). Single runs on the machine of
Section~\ref{sec:setup}; times are the optimization times on $1$ and $12$ threads, and KL
(against a common $P$, lower is better) and $k$NN preservation are means over the runs on
$1$, $4$, $8$ and $12$ threads. ``Rebuilds'' counts the $\mathcal{H}^2$ constructions in
$1{,}000$ iterations. FIt-SNE on the same subsample reaches KL $3.918$ and $k$NN
preservation $0.205$.}
\label{tab:rebuild_freq}
\begin{tabular}{@{}lrrrrr@{}}
\toprule
 & & \multicolumn{2}{c}{time (sec.)} & & \\
\cmidrule(lr){3-4}
Rebuild period & rebuilds & 1 thread & 12 threads & KL & $k$NN pres. \\
\midrule
\multicolumn{6}{l}{\textit{Reusing the matrix, \eqref{eq:stale}}} \\
Every $2$ ($2$ during EE) & 510 & 77.3 & 16.4 & 4.118 & 0.169 \\
\midrule
\multicolumn{6}{l}{\textit{Reusing the force: period after EE}} \\
Every iteration & 1000 & 109.3 & 20.3 & 3.894 & 0.211 \\
Every $2$ ($2$ during EE) & 510 & 62.1 & 11.3 & 3.907 & 0.209 \\
Every $3$ (default) & 293 & 42.2 & 7.4 & 3.943 & 0.203 \\
Every $4$ & 230 & 36.9 & 6.7 & 3.991 & 0.193 \\
Every $6$ & 168 & 30.5 & 5.3 & 4.102 & 0.170 \\
\midrule
\multicolumn{6}{l}{\textit{Reusing the force: period during EE ($r = 3$ afterwards)}} \\
Every $2$ & 347 & 47.1 & 8.6 & 3.939 & 0.202 \\
Every $6$ & 308 & 44.9 & 7.9 & 3.941 & 0.202 \\
Every $10$ (default) & 293 & 42.2 & 7.4 & 3.943 & 0.203 \\
Every $20$ & 282 & 43.8 & 7.9 & 3.946 & 0.202 \\
\bottomrule
\end{tabular}
\end{table}

\section{Implementation of the optimized kernels}
\label{app:kernels}

This appendix gives the details of Section~\ref{sec:cost}.

\subsection{Fused product, renumbering and mixed precision}
\label{sec:impl}

With the repulsive force amortized, no single phase dominates the optimization time
(Table~\ref{tab:breakdown}). Three implementation choices account for much of the measured
performance. All three are based on cache and bandwidth arguments rather than on properties
of the test machine. Their measured effect is given in Table~\ref{tab:ablation}.

\paragraph{One traversal for all $1+d$ products.}
The products $W\mathbf{1}$ and $W\mathbf{y}^{(\ell)}$ share the same matrix, so we compute
them as one multi-column product $W\,[\,\mathbf{1} \mid Y\,]$ with one upward pass, one
application of the near and far field, and one downward pass. This increases the arithmetic
intensity. The near-field phase performs one multiply-add per kernel entry, so applying
$1 + d$ columns in one pass performs $1 + d$ times as much work per evaluated kernel entry,
with no additional evaluation or traversal. The far-field blocks, of rank at most $17$ for $d = 2$, are
too small for BLAS, whose call overhead exceeds the work, and are applied with vectorized
loops. The fused product agrees with $1+d$ separate H2Pack matrix-vector products to a
relative error of $10^{-15}$. With stored blocks in both cases, the fused product is
$1.8\times$ faster than the separate products on one thread and $2.3$, $3.3$ and
$3.7\times$ faster on four, eight and twelve threads, because the separate products are
limited by memory bandwidth.

\paragraph{Renumbering the points in tree order.}
The attractive pass reads $\mathbf{y}_j$ for every nonzero $p_{ij}$. Points that are
neighbors in $P$ are close in the embedding, so if the points are numbered along a
space-filling order of the current embedding, these reads become local rather than random.
The same argument motivates space-filling-curve orderings in $N$-body codes
\cite{warren1993hot} and bandwidth-reducing orderings for sparse matrix-vector products
\cite{cuthill1969bandwidth}. The partition tree of the
$\mathcal{H}^2$ matrix already provides such an order in its leaf-by-leaf permutation of
the points. At the first rebuild at or after iterations $30$, $100$, $250$, $400$,
$600$ and $800$, before the $\mathcal{H}^2$ matrix is built, we permute $P$, $Y$ and all per-point data into the current tree order, and the
cumulative permutation is undone when the embedding is returned. The schedule is a heuristic: the
embedding reorganizes quickly in the early iterations and slowly afterwards, so the order is
refreshed more often at the start of the run. At $500$K points, this
reduces the attractive pass from $47.9$ to $26.1$ seconds on one thread and from $6.0$ to
$3.7$ seconds on twelve; without it, the optimization is $14$--$26\%$ slower
(Table~\ref{tab:ablation}).

\paragraph{Mixed precision in the attractive pass.}
The attractive pass reads the coordinates of the neighbors from an interleaved
single-precision copy of $Y$ and computes $p_{ij}/(1 + \|\mathbf{y}_i-\mathbf{y}_j\|^2)$ in
single precision. The force of each row is accumulated in registers and the row sums in
double precision. The values of $P$ are also read from a single-precision copy, which
halves the memory traffic of the sparse matrix. The main source of error is the rounding
of the coordinates: using $\mathrm{fl}_{32}(Y)$ computes the attractive force of the
embedding rounded to single precision, up to the single-precision rounding of $P$ and of the
arithmetic. Each coordinate is displaced by at most half a
single-precision ulp, i.e., $3.8 \times 10^{-6}$ for $|y| < 128$ (the embedding is
re-centered at every iteration), and in the same way in every pair in which it appears.
Thus the pair forces remain exactly antisymmetric, and no spurious net force is created.
Evaluating the attractive force of the final embedding in both precisions gives a
relative error of $2.0 \times 10^{-5}$ at $250$K points and $2.8 \times 10^{-5}$ at $1$M,
three orders of magnitude below the relative tolerance $10^{-2}$ already accepted for the
repulsive forces. The KL divergence and $k$NN preservation are unchanged at $250$K and
$1$M points, and the attractive pass is $2.0$--$2.3\times$ faster than in double precision
(Table~\ref{tab:ablation}). If
$\max|y|$ exceeds $4096$, beyond which the displacement is no longer negligible, the
implementation reverts to a double-precision gather.

\subsection{Deterministic reductions}

The three reductions in \eqref{eq:Z} run over all $N$ points in parallel. To make the
results independent of the number of threads, they are computed by blocks: the arrays are
divided into fixed blocks of $4{,}096$ entries, the blocks are summed in parallel, and the
block sums are accumulated in index order. The rounding therefore depends only on $N$ and
not on the number of threads. This property is useful for a method whose output is a
picture that users compare across runs.

\section{Full experimental protocol and additional results}
\label{app:protocol}

This appendix gives the details of Section~\ref{sec:setup}.

\subsection{Full protocol}

\paragraph{Dataset.}
All large-scale tests use the 10x Genomics mouse brain single-cell atlas
\cite{tenx2017brain}, generated with the platform of Zheng et al.\ \cite{zheng2017massively}, with $1{,}306{,}127$ cells reduced to $D = 50$ principal
components. We subsample it without replacement to $N \in \{50\text{K}, 100\text{K},
250\text{K}, 500\text{K}, 1\text{M}\}$. The subsample for each pair of size and repetition
is drawn from a seed determined by that pair, so every library in every process receives
the same points. Different repetitions use different subsets, so the spread over
repetitions includes the sampling variance of the data and not only timing noise. Sizes
below $50$K are excluded because their cost is dominated by fixed overheads.

\paragraph{Hardware and software.}
The tests were run on an Apple M5 Max with 18 cores ($12$ performance and $6$ efficiency
cores), $36$ GB of memory and macOS $27.2$. We used $1$, $4$, $8$ and $12$ threads, where
$12$ is the number of performance cores. macOS does not allow threads to be pinned to
cores, so the scheduler may place some work on the slower efficiency cores, and the
reported times are upper bounds on what the hardware can achieve. The software versions are Python 3.13.3; \texttt{h2-tsne} 3.2.0, compiled with
GCC 12.2.0 and libgomp and linked against OpenBLAS 0.3.23; FIt-SNE 1.2.1, compiled locally
against FFTW 3.3.10; openTSNE 1.0.4 (used only to build $P$, see below) and umap-learn 0.5.11 from PyPI wheels; PyNNDescent
0.6.0; numba 0.64.0; NumPy 2.4.3; SciPy 1.17.1; and scikit-learn 1.8.0. The full sweep
consists of $380$ runs with no failures. The original sweep, with three repetitions at
$50$K--$250$K, two at $500$K and one at $1$M ($308$ runs), took $6.1$ hours on
2026-11-01/02; the remaining repetitions at $500$K and $1$M ($72$ runs) took $4.2$ hours on 2026-11-09/10, with the same protocol and
\texttt{h2-tsne} 3.3.0, which differs from 3.2.0 only in the handling of non-random
initializations and in packaging. The ablation and rebuild-schedule tests of
Appendices~\ref{app:h2detail}--\ref{app:protocol} ($112$ single runs with
\texttt{h2-tsne} 3.3.0) were run on 2026-11-10 on the same machine with the same
protocol. The $60$ Barnes--Hut runs of FIt-SNE took $15.5$ hours on 2026-12-07/08 with the same
protocol.

\paragraph{Shared neighbor graph and identical affinities.}
We compare optimizers, so the input to the optimizer is held fixed. For each size,
repetition and thread count, we build one PyNNDescent graph and use it in both t-SNE
codes. \texttt{h2-tsne} receives it as a precomputed distance matrix. The FIt-SNE wrapper
accepts affinities but not a neighbor graph, so FIt-SNE, with either gradient, receives the
symmetric $P$ that the affinity routine of openTSNE \cite{policar2024opentsne} builds from the same
graph. As a result, the codes optimize the same affinities, and their
optimization times differ only in how the gradient is computed. UMAP requires a $k = 15$
graph (its default), which is built by the same code and passed in as precomputed.
Otherwise, UMAP runs with its defaults and its own fuzzy-set affinities.

\paragraph{Protocol.}
All runs use perplexity $30$, $k = 90$ neighbors, $d = 2$, $1{,}000$ iterations, early
exaggeration $12$ for $250$ iterations with momentum $0.5$ and then $0.8$, and a random
initialization seeded by the repetition index. Convergence-based early stopping is disabled
in all libraries, so every run performs exactly $1{,}000$ iterations. \texttt{h2-tsne} uses
its defaults: $\varepsilon = 10^{-2}$, $r = 3$, $r_{\mathrm{EE}} = 10$, leaf size $100$ and
double precision except in the attractive pass (Appendix~\ref{app:kernels}). We use $1$, $4$, $8$ and $12$ threads and three
repetitions for every size. Each run is a fresh process with all
threading environment variables set before any import.

\paragraph{Timing columns.}
The $k$NN time is the PyNNDescent build time. The just-in-time compilation of numba, a
per-process constant of about four seconds independent of $N$, is performed on a small
input before the timer starts and is excluded throughout. The setup time is the time from
the completed graph to the first iteration, i.e., perplexity calibration, symmetrization,
initialization and the first $\mathcal{H}^2$ construction. The optimization time is the time of the iteration loop. Since FIt-SNE reads
$P$ from disk in our test harness (a property of the harness, not of the library), its
end-to-end front end is measured separately as its own Annoy \cite{annoy} search plus calibration, with
one repetition per size. UMAP does not report the times of its phases separately and is
timed as a single \texttt{fit\_transform} call. Peak memory is the maximum resident set
size over the parent and child processes.

\paragraph{Optimizer settings across libraries.}
Each library uses its own automatic learning-rate rule. For FIt-SNE and \texttt{h2-tsne},
this rule is $\max(200, N/12)$ throughout the run. The gradient conventions also
differ: \texttt{h2-tsne} keeps the factor $4$ in \eqref{eq:gradient}, whereas FIt-SNE
omits it, so at the same nominal learning rate the effective step of
\texttt{h2-tsne} is four times that of FIt-SNE. In addition, FIt-SNE clips the
update of each point to a norm of $5$, and \texttt{h2-tsne} does not. The comparison is
therefore quality-matched; the optimizers are not identically configured. Two observations
support this interpretation. First, the factor-corrected rate $\eta = N/48$, which gives
exactly the effective step of FIt-SNE, was tested in \texttt{h2-tsne} and gives a higher
KL divergence than $N/12$ at $250$K points ($3.98$ against $3.94$), so the quality match of
Section~\ref{sec:quality} is not due to a larger step. Second, the timings are unaffected,
since the cost of an iteration does not depend on the step size and every run performs
exactly $1{,}000$ iterations.

\subsection{Ablation of the implementation choices}
\label{sec:round}

Table~\ref{tab:ablation} switches off one implementation choice at a time, with all other
settings at their defaults, and reports the optimization time on $1$, $4$, $8$ and $12$
threads. The tests use the subsample of the first repetition, the protocol of
Section~\ref{sec:setup} and the machine of the sweep; each configuration is a single run,
so differences of a few percent are within the timing noise. Apart from the rebuild
schedule and the proxy tolerance, no choice changes the KL divergence by more than $0.2\%$.

The force reuse is the largest single factor: rebuilding and multiplying at every iteration
costs $2.6$--$2.8\times$ more and improves the KL divergence by only $1.2\%$. Among the
kernel choices, the fused product matters most on many threads ($1.2\times$ on one thread,
$1.8\times$ on twelve), because the separate products traverse the matrix $1 + d$ times and
are limited by memory bandwidth. Single precision in the attractive pass is worth
$1.3$--$1.4\times$ at $250$K and $1$M points, renumbering $1.1$--$1.3\times$, and the leaf
size $m = 100$ instead of the H2Pack default $1.1$--$1.2\times$. The just-in-time blocks
save memory rather than time (Appendix~\ref{sec:leaf}). No single kernel choice is
decisive; together with the force reuse, they set the constant of the linear cost.

\begin{table}[htbp]
\centering
\small
\setlength{\tabcolsep}{4pt}
\caption{Ablation of the implementation choices of \texttt{h2-tsne} (10x Mouse, subsample
of the first repetition). Each row switches off one choice; all other settings are the
defaults. Single runs on the machine of Section~\ref{sec:setup}. ``Slowdown'' is the range
over the four thread counts of the time relative to the default at the same $N$; KL
(against a common $P$) and $k$NN preservation are means over the four thread counts.}
\label{tab:ablation}
\begin{tabular}{@{}lrrrrrrr@{}}
\toprule
 & \multicolumn{4}{c}{optimization time (sec.)} & & & \\
\cmidrule(lr){2-5}
Configuration & 1 & 4 & 8 & 12 threads & slowdown & KL & $k$NN pres. \\
\midrule
\multicolumn{8}{l}{\textit{$N = 250$K}} \\
Default (all choices enabled) & 42.2 & 13.3 & 8.9 & 7.4 & --- & 3.943 & 0.203 \\
Attractive pass in double precision & 57.5 & 18.0 & 11.6 & 9.4 & 1.27--1.36$\times$ & 3.942 & 0.203 \\
\quad single-precision divide only & 47.7 & 15.3 & 9.9 & 8.0 & 1.09--1.15$\times$ & 3.943 & 0.203 \\
No renumbering & 53.0 & 16.8 & 10.7 & 8.6 & 1.16--1.26$\times$ & 3.942 & 0.202 \\
Stored $B$ and $D$ blocks & 44.3 & 14.7 & 9.8 & 8.2 & 1.05--1.12$\times$ & 3.943 & 0.203 \\
Separate products, stored blocks & 51.9 & 18.7 & 14.6 & 13.5 & 1.23--1.83$\times$ & 3.943 & 0.203 \\
Leaf size $m = 200$ (H2Pack default) & 50.7 & 15.9 & 10.2 & 8.2 & 1.11--1.20$\times$ & 3.937 & 0.202 \\
Leaf size $m = 64$ & 43.8 & 14.4 & 9.7 & 8.0 & 1.04--1.09$\times$ & 3.944 & 0.202 \\
Leaf size $m = 40$ & 45.1 & 15.2 & 10.7 & 9.0 & 1.07--1.22$\times$ & 3.944 & 0.202 \\
Proxy-point tolerance $10^{-4}$ & 49.7 & 16.2 & 10.5 & 8.6 & 1.17--1.22$\times$ & 3.922 & 0.204 \\
No force reuse (rebuild every iteration) & 109.3 & 35.9 & 24.4 & 20.3 & 2.59--2.75$\times$ & 3.894 & 0.211 \\
\midrule
\multicolumn{8}{l}{\textit{$N = 500$K}} \\
Default & 84.1 & 26.9 & 18.2 & 14.9 & --- & 4.496 & 0.154 \\
No renumbering & 106.4 & 33.4 & 21.2 & 17.0 & 1.14--1.26$\times$ & 4.496 & 0.155 \\
Stored $B$ and $D$ blocks & 86.0 & 28.1 & 18.6 & 15.6 & 1.02--1.05$\times$ & 4.495 & 0.155 \\
\midrule
\multicolumn{8}{l}{\textit{$N = 1$M}} \\
Default & 163.3 & 55.6 & 36.2 & 29.0 & --- & 5.033 & 0.115 \\
Attractive pass in double precision & 226.4 & 72.8 & 47.8 & 37.9 & 1.30--1.39$\times$ & 5.030 & 0.116 \\
\bottomrule
\end{tabular}
\end{table}

Two of the decisions behind the method are correctness fixes rather than optimizations,
and both were found only because the comparison required matched quality: the instability
of reusing the matrix (Section~\ref{sec:reuse}) and the uniform $P$ produced by a common
exponent clamp in the perplexity calibration (Remark~\ref{rem:clamp}). Neither is specific
to this implementation.

\subsection{Portability of the individual changes}

All measurements were taken on one machine, so we classify the choices by the kind of
argument that justifies them. The algorithmic choices (force reuse and the staged rebuild
schedule) are independent of the hardware and account for a factor of $2.6$--$2.8$ at
$250$K points. Their risk lies in the data rather than in the machine. The memory-system
and kernel choices (the fused product, renumbering, mixed precision and the just-in-time
blocks) are based on bandwidth, cache-miss and call-overhead arguments that hold on any
cache-based CPU. Their ratios will differ on other machines; if anything, the unusually high
memory bandwidth of the test machine understates the benefit of reducing memory traffic.
The tuned constants (leaf size, block size and renumbering schedule) should be checked once
on x86, although the analysis of Appendix~\ref{sec:leaf} shows that the H2Pack default of
$200$ is too large for a kernel of maximum rank $17$, and this conclusion is robust.

\section{Full two-dimensional results}
\label{app:full2d}

This appendix gives the complete results of the two-dimensional sweep of
Section~\ref{sec:benchmark} for all four thread counts.

\subsection{Optimization time and scaling}

\begin{figure}[htbp]
\centering
\includegraphics[width=\textwidth]{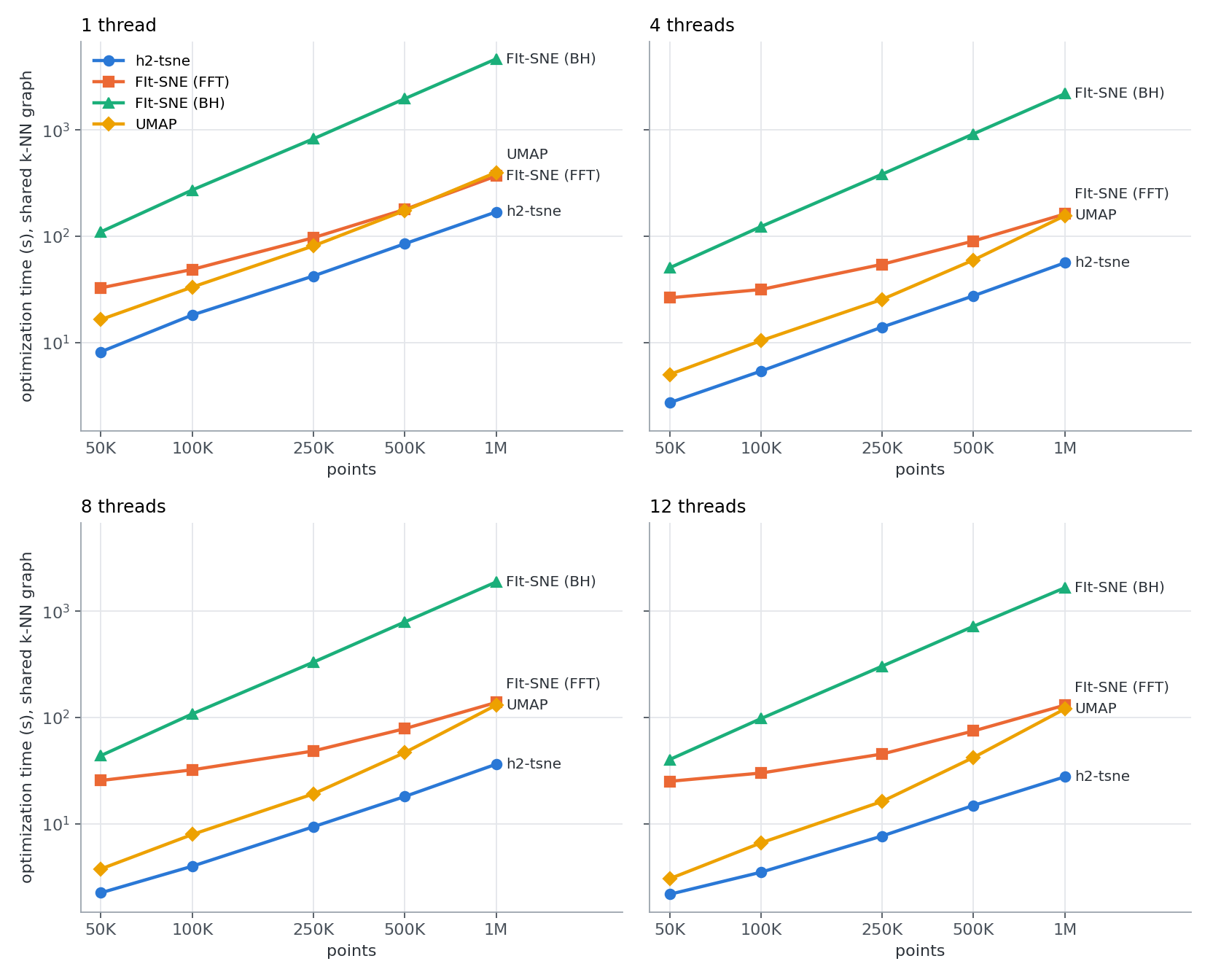}
\caption{Optimization time against the number of points on the 10x Mouse dataset, at $1$,
$4$, $8$ and $12$ threads (left to right, then top to bottom), on log--log axes. Setting as
in Figure~\ref{fig:opt_time}; the spread over repetitions is given in
Table~\ref{tab:headline}.}
\label{fig:opt_time_all}
\end{figure}

Table~\ref{tab:headline} in Section~\ref{sec:controlled} lists the optimization time for
all thread counts, and Table~\ref{tab:slopes} the fitted growth exponents. Figure~\ref{fig:opt_time_all} plots the
times on $1$, $4$, $8$ and $12$ threads.

\texttt{h2-tsne} is the fastest of the t-SNE codes for all sizes and thread counts.
Compared with FIt-SNE's FFT gradient, it is $2.1$--$4.0\times$ faster on one thread, $2.9$--$9.7\times$
on four, $3.8$--$11.4\times$ on eight and $4.7$--$11.6\times$ on twelve threads. Compared
with its Barnes--Hut gradient, the corresponding ranges are $13.4$--$27.5\times$,
$18.5$--$38.9\times$, $19.5$--$51.8\times$ and $18.5$--$59.9\times$; they grow with $N$
because the Barnes--Hut cost grows like $N\log N$ (Table~\ref{tab:slopes}). UMAP, which solves a different problem, is also slower than
\texttt{h2-tsne} in the optimization phase, by $1.8$--$2.4\times$ on one thread,
$1.8$--$2.8\times$ on four, $1.7$--$3.6\times$ on eight and $1.4$--$4.4\times$ on twelve.
This holds only for the optimization phase. The neighbor search of UMAP with $k = 15$ is
much cheaper, which keeps its end-to-end time competitive
(Table~\ref{tab:end_to_end_compact}).

\paragraph{Empirical scaling.}
Table~\ref{tab:slopes} lists the least-squares slope of $\log t$ against $\log N$. On one
thread, the exponent of \texttt{h2-tsne} is $1.00$ over both the full range and
$250$K--$1$M, with $t_{1\text{M}}/t_{250\text{K}} = 4.01$ compared with the ideal value
$4.00$. This confirms the $O(N)$ cost of Section~\ref{sec:reform} over a factor of twenty
in $N$. The exponents of the individual phases show where this behavior comes from. The
fused matrix-vector product scales with exponent $0.99$--$1.02$ on one thread. The
$\mathcal{H}^2$ construction scales sublinearly, with exponent $0.88$--$0.94$ over all thread counts, because its
per-level and proxy-point overheads are amortized over more points as $N$ grows. The
attractive pass is slightly superlinear, with exponent $1.06$--$1.18$ on one, four and
eight threads and $0.98$--$1.09$ on twelve. It is an $O(Nk)$ operation whose constant
depends on the cache, and even with renumbering (Appendix~\ref{sec:impl}), this constant
grows once the embedding no longer fits in the last-level cache. We therefore expect the
attractive pass to determine the scaling at much larger $N$.

\begin{table}[htbp]
\centering
\small
\caption{Empirical growth of the optimization time with $N$: least-squares slope of
$\log t$ against $\log N$, and time ratios. A slope of $1$ and ratios of $4$ and $20$
correspond to linear scaling. UMAP's exponent is not a statement about its algorithm:
its number of SGD epochs decreases with $N$. FIt-SNE (BH) grows like $N \log N$.}
\label{tab:slopes}
\begin{tabular}{l|rr|rr}
\toprule
& \multicolumn{2}{c|}{fitted slope} & \multicolumn{2}{c}{time ratio} \\
& $50$K--$1$M & $250$K--$1$M & $t_{1\text{M}}/t_{250\text{K}}$ & $t_{1\text{M}}/t_{50\text{K}}$ \\
\midrule
\multicolumn{5}{l}{\textit{1 thread}} \\
\texttt{h2-tsne} & 1.00 & 1.00 & 4.01 & 20.7 \\
FIt-SNE (FFT) & 0.81 & 0.96 & 3.81 & 11.3 \\
FIt-SNE (BH) & 1.25 & 1.25 & 5.65 & 42.3 \\
UMAP & 1.05 & 1.15 & 4.92 & 24.2 \\
PyNNDescent ($k = 90$) & 1.03 & 1.02 & 4.11 & 22.1 \\
\quad attractive pass & 1.11 & 1.16 & 4.98 & 28.4 \\
\quad $\mathcal{H}^2$ rebuild & 0.91 & 0.91 & 3.54 & 15.6 \\
\quad $\mathcal{H}^2$ matvec & 0.99 & 1.02 & 4.11 & 21.2 \\
\midrule
\multicolumn{5}{l}{\textit{4 threads}} \\
\texttt{h2-tsne} & 1.01 & 1.01 & 4.04 & 20.7 \\
FIt-SNE (FFT) & 0.61 & 0.79 & 2.98 & 6.1 \\
FIt-SNE (BH) & 1.26 & 1.26 & 5.73 & 43.5 \\
UMAP & 1.13 & 1.31 & 6.14 & 31.2 \\
PyNNDescent ($k = 90$) & 1.03 & 1.01 & 4.05 & 21.6 \\
\quad attractive pass & 1.14 & 1.18 & 5.13 & 30.3 \\
\quad $\mathcal{H}^2$ rebuild & 0.94 & 0.93 & 3.65 & 16.7 \\
\quad $\mathcal{H}^2$ matvec & 1.02 & 1.01 & 4.07 & 21.5 \\
\midrule
\multicolumn{5}{l}{\textit{8 threads}} \\
\texttt{h2-tsne} & 0.93 & 0.98 & 3.88 & 16.2 \\
FIt-SNE (FFT) & 0.56 & 0.76 & 2.86 & 5.4 \\
FIt-SNE (BH) & 1.25 & 1.25 & 5.69 & 43.0 \\
UMAP & 1.16 & 1.39 & 6.85 & 34.8 \\
PyNNDescent ($k = 90$) & 1.03 & 1.01 & 4.03 & 21.7 \\
\quad attractive pass & 1.06 & 1.15 & 4.90 & 23.9 \\
\quad $\mathcal{H}^2$ rebuild & 0.91 & 0.94 & 3.66 & 15.0 \\
\quad $\mathcal{H}^2$ matvec & 0.94 & 0.98 & 3.91 & 16.6 \\
\midrule
\multicolumn{5}{l}{\textit{12 threads}} \\
\texttt{h2-tsne} & 0.86 & 0.93 & 3.61 & 12.8 \\
FIt-SNE (FFT) & 0.55 & 0.76 & 2.88 & 5.2 \\
FIt-SNE (BH) & 1.24 & 1.23 & 5.48 & 41.3 \\
UMAP & 1.21 & 1.45 & 7.44 & 39.6 \\
PyNNDescent ($k = 90$) & 1.03 & 0.99 & 3.95 & 21.5 \\
\quad attractive pass & 0.98 & 1.09 & 4.51 & 18.2 \\
\quad $\mathcal{H}^2$ rebuild & 0.88 & 0.91 & 3.53 & 13.3 \\
\quad $\mathcal{H}^2$ matvec & 0.86 & 0.93 & 3.63 & 12.6 \\
\bottomrule
\end{tabular}
\end{table}

\subsection{End-to-end time and memory}

Table~\ref{tab:end_to_end_compact} adds the front end of each library, i.e., its own
neighbor search and affinity construction, which gives the time a user waits for an
embedding. End to end, \texttt{h2-tsne} is $1.5$--$2.0\times$ faster than FIt-SNE on one
thread, $2.0$--$4.3\times$ on four and $3.1$--$6.6\times$ on twelve threads. These ratios
are much smaller than for the optimization alone. The reason is that for
\texttt{h2-tsne}, the front end now takes $48$--$63\%$ of the total time, so the
end-to-end time is determined mainly by a cost that does not involve the repulsive forces
(Section~\ref{sec:breakdown}). Against FIt-SNE's Barnes--Hut gradient, the end-to-end ratios are
$5.7$--$11.0\times$ on one thread and $10.3$--$25.2\times$ on twelve.

\begin{table}[htbp]
\centering
\small
\caption{End-to-end time (in seconds), each library with its own $k$NN front end
(FIt-SNE uses its bundled Annoy search with either gradient, FFT or Barnes--Hut (BH), and UMAP
a $k = 15$ graph), and its ratio to that of \texttt{h2-tsne}. ``Front end share'' is the fraction of the total time of
\texttt{h2-tsne} spent before the first iteration.}
\label{tab:end_to_end_compact}
\begin{tabular}{l|rrrr|rr|r}
\toprule
& \multicolumn{4}{c|}{end-to-end time (sec.)} & \multicolumn{2}{c|}{ratio to \texttt{h2-tsne}} & front end \\
$N$ & \texttt{h2-tsne} & FFT & BH & UMAP & FFT & BH & share \\
\midrule
\multicolumn{8}{l}{\textit{1 thread}} \\
50K & 21.1 & 42.2 & 119.4 & 17.2 & 2.00$\times$ & 5.66$\times$ & 61\% \\
100K & 45.7 & 71.2 & 294.7 & 34.9 & 1.56$\times$ & 6.45$\times$ & 60\% \\
250K & 111.1 & 169.1 & 896.0 & 86.0 & 1.52$\times$ & 8.07$\times$ & 62\% \\
500K & 224.0 & 342.1 & 2128.2 & 185.6 & 1.53$\times$ & 9.50$\times$ & 62\% \\
1M & 455.0 & 704.1 & 4991.2 & 424.8 & 1.55$\times$ & 10.97$\times$ & 63\% \\
\midrule
\multicolumn{8}{l}{\textit{4 threads}} \\
50K & 6.9 & 29.9 & 54.0 & 5.3 & 4.31$\times$ & 7.78$\times$ & 61\% \\
100K & 14.1 & 39.8 & 131.6 & 11.0 & 2.81$\times$ & 9.31$\times$ & 62\% \\
250K & 36.3 & 79.8 & 408.4 & 27.0 & 2.20$\times$ & 11.24$\times$ & 62\% \\
500K & 72.8 & 147.4 & 975.3 & 63.3 & 2.02$\times$ & 13.39$\times$ & 62\% \\
1M & 147.8 & 289.8 & 2321.0 & 164.4 & 1.96$\times$ & 15.70$\times$ & 62\% \\
\midrule
\multicolumn{8}{l}{\textit{8 threads}} \\
50K & 4.8 & 28.2 & 46.3 & 3.9 & 5.88$\times$ & 9.67$\times$ & 53\% \\
100K & 9.3 & 38.6 & 114.4 & 8.3 & 4.14$\times$ & 12.29$\times$ & 57\% \\
250K & 22.8 & 68.8 & 351.1 & 20.1 & 3.02$\times$ & 15.41$\times$ & 59\% \\
500K & 45.2 & 123.7 & 836.4 & 49.0 & 2.74$\times$ & 18.50$\times$ & 60\% \\
1M & 90.5 & 233.1 & 1976.3 & 135.8 & 2.58$\times$ & 21.84$\times$ & 60\% \\
\midrule
\multicolumn{8}{l}{\textit{12 threads}} \\
50K & 4.1 & 27.4 & 42.5 & 3.2 & 6.61$\times$ & 10.25$\times$ & 48\% \\
100K & 7.5 & 36.4 & 104.1 & 6.9 & 4.82$\times$ & 13.81$\times$ & 53\% \\
250K & 18.1 & 62.7 & 320.9 & 17.1 & 3.45$\times$ & 17.68$\times$ & 58\% \\
500K & 35.9 & 115.3 & 761.5 & 43.9 & 3.21$\times$ & 21.22$\times$ & 58\% \\
1M & 69.2 & 214.7 & 1746.2 & 124.6 & 3.10$\times$ & 25.24$\times$ & 60\% \\
\bottomrule
\end{tabular}
\end{table}

At $N = 1$M, the mean peak memory of \texttt{h2-tsne} is $11.8$ GB on one thread, $11.9$ GB on
four and $13.7$ GB on eight and twelve threads, compared with $9.0$--$10.8$ GB for
FIt-SNE with its FFT gradient, $9.6$--$10.6$ GB with its Barnes--Hut gradient and $11.1$--$12.9$ GB for UMAP. The memory usage of
\texttt{h2-tsne} is thus the highest of the four codes, mainly because it stores $P$ in
both double and single precision and needs additional storage for the renumbering and the
nested bases. All four codes fit one million points in the $36$ GB of the test machine.

\begin{figure}[htbp]
\centering
\includegraphics[width=0.85\textwidth]{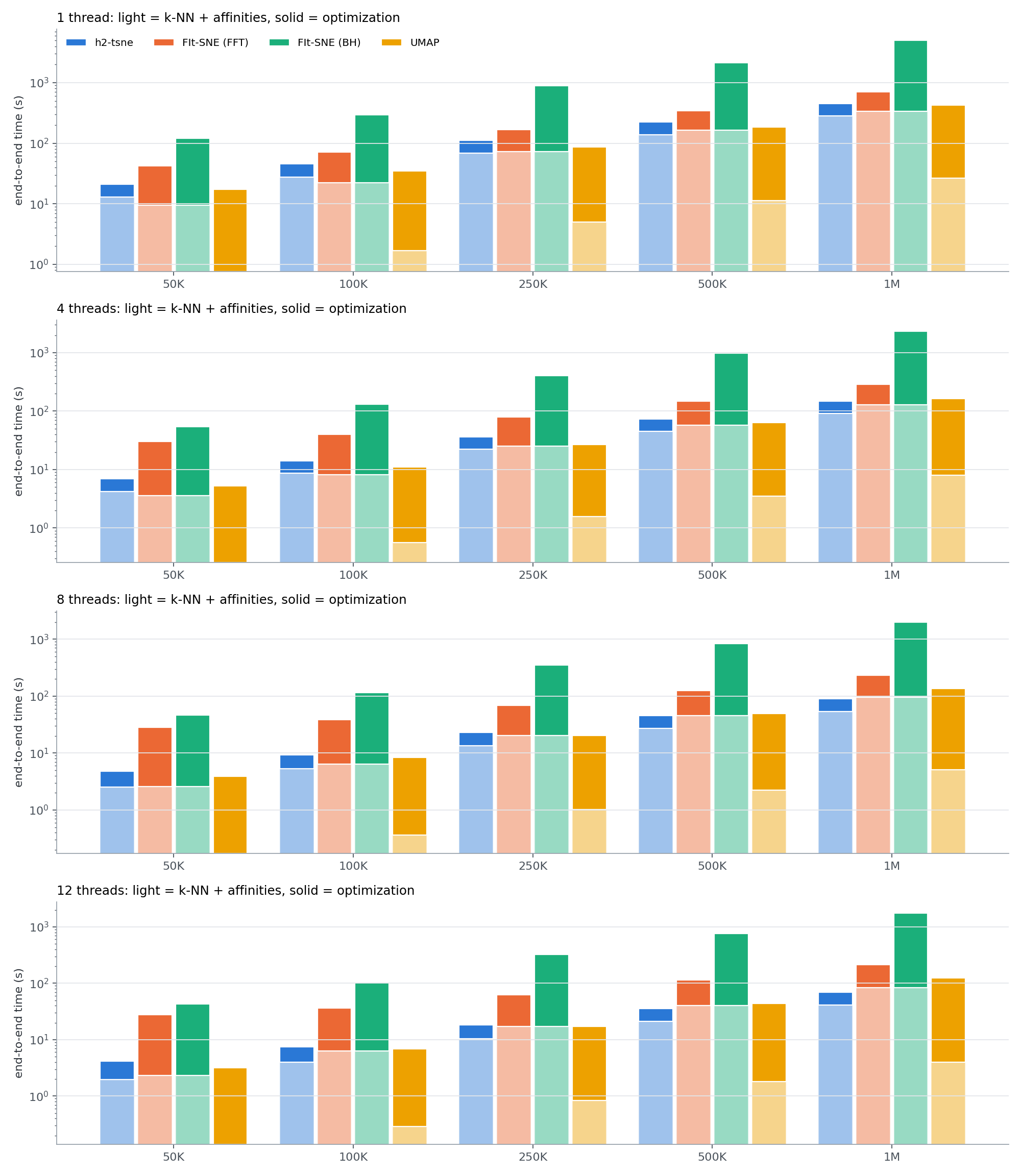}
\caption{End-to-end time of each library at $1$, $4$, $8$ and $12$ threads (top to bottom).
The light part of each bar is the $k$NN search and affinity construction, and the solid
part the optimization. The vertical axis is logarithmic, so the lengths of the two parts do
not represent their shares of the total; Table~\ref{tab:end_to_end_compact} gives the
shares.}
\label{fig:time_breakdown}
\end{figure}

\subsection{Parallel scalability}

We now consider the speedup of the optimization from one thread to $4$, $8$ and $12$
threads, listed in Table~\ref{tab:threads}.
\begin{table}[htbp]
\centering
\footnotesize
\setlength{\tabcolsep}{3pt}
\caption{Speedup of the optimization from $1$ to $4$, $8$ and $12$ threads ($12$ is
the number of performance cores of the machine). ``FFT'' and ``BH'' are FIt-SNE with its FFT and its Barnes--Hut gradient. ``PyNNDescent'' is the speedup of
the shared $k$NN search, and the last three columns split the optimization of
\texttt{h2-tsne} into its phases.}
\label{tab:threads}
\begin{tabular}{l|rrrrr|rrr}
\toprule
& \multicolumn{5}{c|}{speedup} & \multicolumn{3}{c}{phases of \texttt{h2-tsne}} \\
$N$ & \texttt{h2-tsne} & FFT & BH & UMAP & PyNNDescent & attractive & rebuild & matvec \\
\midrule
\multicolumn{9}{l}{\textit{4 threads}} \\
50K & 3.0$\times$ & 1.2$\times$ & 2.2$\times$ & 3.3$\times$ & 3.2$\times$ & 3.5$\times$ & 2.9$\times$ & 3.1$\times$ \\
100K & 3.4$\times$ & 1.5$\times$ & 2.2$\times$ & 3.2$\times$ & 3.3$\times$ & 3.6$\times$ & 3.0$\times$ & 3.9$\times$ \\
250K & 3.0$\times$ & 1.8$\times$ & 2.2$\times$ & 3.2$\times$ & 3.2$\times$ & 3.4$\times$ & 2.8$\times$ & 3.1$\times$ \\
500K & 3.1$\times$ & 2.0$\times$ & 2.1$\times$ & 2.9$\times$ & 3.2$\times$ & 3.3$\times$ & 2.8$\times$ & 3.3$\times$ \\
1M & 3.0$\times$ & 2.3$\times$ & 2.1$\times$ & 2.5$\times$ & 3.3$\times$ & 3.3$\times$ & 2.7$\times$ & 3.1$\times$ \\
\midrule
\multicolumn{9}{l}{\textit{8 threads}} \\
50K & 3.6$\times$ & 1.3$\times$ & 2.5$\times$ & 4.4$\times$ & 5.6$\times$ & 4.7$\times$ & 3.8$\times$ & 3.9$\times$ \\
100K & 4.5$\times$ & 1.5$\times$ & 2.5$\times$ & 4.2$\times$ & 5.7$\times$ & 5.3$\times$ & 4.1$\times$ & 5.6$\times$ \\
250K & 4.5$\times$ & 2.0$\times$ & 2.5$\times$ & 4.2$\times$ & 5.6$\times$ & 5.5$\times$ & 4.0$\times$ & 4.7$\times$ \\
500K & 4.7$\times$ & 2.3$\times$ & 2.5$\times$ & 3.7$\times$ & 5.6$\times$ & 5.6$\times$ & 3.9$\times$ & 5.3$\times$ \\
1M & 4.7$\times$ & 2.7$\times$ & 2.5$\times$ & 3.0$\times$ & 5.7$\times$ & 5.5$\times$ & 3.9$\times$ & 4.9$\times$ \\
\midrule
\multicolumn{9}{l}{\textit{12 threads}} \\
50K & 3.8$\times$ & 1.3$\times$ & 2.7$\times$ & 5.4$\times$ & 7.5$\times$ & 4.9$\times$ & 4.3$\times$ & 3.8$\times$ \\
100K & 5.2$\times$ & 1.6$\times$ & 2.8$\times$ & 5.0$\times$ & 7.7$\times$ & 6.3$\times$ & 4.9$\times$ & 6.2$\times$ \\
250K & 5.5$\times$ & 2.1$\times$ & 2.7$\times$ & 5.0$\times$ & 7.4$\times$ & 7.0$\times$ & 5.0$\times$ & 5.7$\times$ \\
500K & 5.7$\times$ & 2.4$\times$ & 2.7$\times$ & 4.1$\times$ & 7.4$\times$ & 7.2$\times$ & 4.8$\times$ & 6.3$\times$ \\
1M & 6.1$\times$ & 2.8$\times$ & 2.8$\times$ & 3.3$\times$ & 7.7$\times$ & 7.7$\times$ & 5.0$\times$ & 6.4$\times$ \\
\bottomrule
\end{tabular}
\end{table}

For $N \ge 100$K, the optimization of \texttt{h2-tsne} achieves a speedup of
$3.0$--$3.4\times$ on four threads, $4.5$--$4.7\times$ on eight and $5.2$--$6.1\times$ on
twelve. The attractive pass scales best ($3.3$--$3.6\times$, $5.3$--$5.6\times$ and
$6.3$--$7.7\times$), and the $\mathcal{H}^2$ construction scales worst ($2.7$--$3.0\times$,
$3.9$--$4.1\times$ and $4.8$--$5.0\times$). The construction contains the least parallel
work, the partition of the points into the tree: at $1$M points, in a single development
run, it takes $11.6$\,s of the $51.7$\,s construction on one thread and $3.2$\,s of $11.2$\,s
on twelve, a speedup of $3.6\times$ against $7.2\times$ for the nested bases. Its share of
the construction grows from $22\%$ to $28\%$, and it would dominate on $32$ to $64$ threads.

\subsection{Breakdown of the optimization time}
\label{app:breakdown}

Table~\ref{tab:breakdown} splits the optimization time of \texttt{h2-tsne} into its
phases. The repulsive forces, which are the entire $O(N^2)$ cost of direct t-SNE, are now
split between the $\mathcal{H}^2$ construction ($31$--$43\%$) and the matrix-vector product
($30$--$37\%$). The sparse attractive pass, which every t-SNE implementation performs, takes
$20$--$35\%$, and its share grows with $N$. The optimization time per point is nearly
constant over a factor of twenty in $N$: $0.164$--$0.182$\,ms on one thread,
$0.054$--$0.056$\,ms on four, $0.036$--$0.045$\,ms on eight and $0.028$--$0.043$\,ms on
twelve. This is the linear scaling of Table~\ref{tab:slopes} expressed in a different unit.
Over the whole run, the one-time front end, which consists mostly of the neighbor search,
takes $48$--$63\%$ of the end-to-end time (Table~\ref{tab:end_to_end_compact}). Thus,
further work on the repulsive forces has to be weighed against work on approximate
nearest-neighbor search, which now takes the majority of the time.

\begin{table}[htbp]
\centering
\small
\caption{Breakdown of the optimization time of \texttt{h2-tsne} (in seconds, $1{,}000$
iterations; percentages are shares of ``optimize''). ``Attractive'' is the sparse pass over
$P$; ``rebuild'' is the tree partition, proxy-point ID and basis construction of the $292$
$\mathcal{H}^2$ rebuilds after the first, which is part of the setup; ``matvec'' is the fused product $\widetilde{W}[\mathbf{1} \mid
Y]$, including the just-in-time evaluation of the near- and far-field blocks; ``other'' is
the momentum update, centering, renumbering and the additions of the reused force.
``Setup'' is the perplexity calibration, symmetrization and initialization from the given
$k$NN graph, and ``ms/point'' is the optimization time per point.}
\label{tab:breakdown}
\begin{tabular}{lrrrrrrr}
\toprule
$N$ & optimize & attractive & rebuild & matvec & other & setup & ms/point \\
\midrule
\multicolumn{8}{l}{\textit{1 thread}} \\
50K & 8.2 & 2.1 (26\%) & 3.4 (42\%) & 2.6 (31\%) & 0.1 & 0.8 & 0.164 \\
100K & 18.2 & 4.6 (25\%) & 6.7 (37\%) & 6.6 (37\%) & 0.2 & 1.6 & 0.182 \\
250K & 42.2 & 12.0 (28\%) & 15.0 (36\%) & 13.2 (31\%) & 2.0 & 3.6 & 0.169 \\
500K & 85.0 & 26.5 (31\%) & 28.6 (34\%) & 28.8 (34\%) & 1.0 & 7.9 & 0.170 \\
1M & 169.3 & 59.8 (35\%) & 53.2 (31\%) & 54.3 (32\%) & 2.0 & 17.7 & 0.169 \\
\midrule
\multicolumn{8}{l}{\textit{4 threads}} \\
50K & 2.7 & 0.6 (22\%) & 1.2 (43\%) & 0.8 (30\%) & 0.1 & 0.4 & 0.054 \\
100K & 5.4 & 1.3 (23\%) & 2.2 (41\%) & 1.7 (32\%) & 0.2 & 0.8 & 0.054 \\
250K & 14.0 & 3.6 (26\%) & 5.3 (38\%) & 4.3 (31\%) & 0.7 & 2.0 & 0.056 \\
500K & 27.5 & 8.0 (29\%) & 10.2 (37\%) & 8.8 (32\%) & 0.5 & 4.3 & 0.055 \\
1M & 56.4 & 18.4 (33\%) & 19.4 (35\%) & 17.6 (31\%) & 1.0 & 9.1 & 0.056 \\
\midrule
\multicolumn{8}{l}{\textit{8 threads}} \\
50K & 2.2 & 0.5 (20\%) & 0.9 (40\%) & 0.7 (30\%) & 0.2 & 0.4 & 0.045 \\
100K & 4.0 & 0.9 (22\%) & 1.7 (41\%) & 1.2 (30\%) & 0.3 & 0.7 & 0.040 \\
250K & 9.4 & 2.2 (24\%) & 3.7 (40\%) & 2.8 (30\%) & 0.6 & 1.8 & 0.037 \\
500K & 18.0 & 4.8 (26\%) & 7.3 (40\%) & 5.5 (30\%) & 0.6 & 3.5 & 0.036 \\
1M & 36.4 & 10.8 (30\%) & 13.6 (37\%) & 11.0 (30\%) & 0.9 & 7.4 & 0.036 \\
\midrule
\multicolumn{8}{l}{\textit{12 threads}} \\
50K & 2.2 & 0.4 (20\%) & 0.8 (37\%) & 0.7 (31\%) & 0.3 & 0.4 & 0.043 \\
100K & 3.5 & 0.7 (21\%) & 1.4 (39\%) & 1.1 (30\%) & 0.3 & 0.7 & 0.035 \\
250K & 7.7 & 1.7 (22\%) & 3.0 (39\%) & 2.3 (30\%) & 0.6 & 1.7 & 0.031 \\
500K & 14.9 & 3.7 (25\%) & 6.0 (40\%) & 4.6 (31\%) & 0.6 & 3.3 & 0.030 \\
1M & 27.7 & 7.7 (28\%) & 10.7 (38\%) & 8.4 (30\%) & 0.9 & 6.8 & 0.028 \\
\bottomrule
\end{tabular}
\end{table}

\subsection{Embedding quality}

A comparison of speed is meaningful only if the embeddings are of comparable quality, since
the parameters of every method trade accuracy for time ($\varepsilon$ and $r$ for
\texttt{h2-tsne}, $p$ and $N_{\mathrm{int}}$ for FIt-SNE). Table~\ref{tab:quality} scores
all four embeddings of every test against the common $P$ of \eqref{eq:common_kl}.

\begin{table}[htbp]
\centering
\footnotesize
\setlength{\tabcolsep}{3pt}
\caption{Embedding quality against one common perplexity-$30$ $P$. ``KL'' is
$\mathrm{KL}(P\|Q)$ (lower is better; $Z$ estimated from $1{,}000$ anchor rows), given as
the mean $\pm$ sample standard deviation over repetitions; ``pres.'' is the mean $k$NN
preservation at $k = 10$ on $5{,}000$ query points (higher is better). \texttt{h2-tsne} and FIt-SNE (FFT) are
\emph{matched} when each is within $3\%$ (KL) and $0.015$ ($k$NN preservation) of the
better of the two; this holds in all twenty cells on the means shown and in every
repetition. FIt-SNE (BH) and UMAP are shown for reference.}
\label{tab:quality}
\begin{tabular}{l|cr|cr|cr|cr}
\toprule
& \multicolumn{2}{c|}{\texttt{h2-tsne}} & \multicolumn{2}{c|}{FIt-SNE (FFT)} & \multicolumn{2}{c|}{FIt-SNE (BH)} & \multicolumn{2}{c}{UMAP (ref.)} \\
$N$ & KL & pres. & KL & pres. & KL & pres. & KL & pres. \\
\midrule
\multicolumn{9}{l}{\textit{1 thread}} \\
50K & 2.775 $\pm$ 0.012 & 0.301 & 2.754 $\pm$ 0.010 & 0.302 & 2.901 $\pm$ 0.012 & 0.276 & 4.660 $\pm$ 0.030 & 0.106 \\
100K & 3.267 $\pm$ 0.009 & 0.259 & 3.252 $\pm$ 0.010 & 0.262 & 3.387 $\pm$ 0.033 & 0.233 & 5.265 $\pm$ 0.021 & 0.076 \\
250K & 3.948 $\pm$ 0.003 & 0.200 & 3.921 $\pm$ 0.004 & 0.204 & 4.035 $\pm$ 0.013 & 0.177 & 6.078 $\pm$ 0.004 & 0.048 \\
500K & 4.493 $\pm$ 0.006 & 0.154 & 4.470 $\pm$ 0.010 & 0.156 & 4.562 $\pm$ 0.014 & 0.136 & 6.705 $\pm$ 0.012 & 0.033 \\
1M & 5.033 $\pm$ 0.015 & 0.113 & 5.022 $\pm$ 0.004 & 0.114 & 5.122 $\pm$ 0.008 & 0.097 & 7.324 $\pm$ 0.016 & 0.023 \\
\midrule
\multicolumn{9}{l}{\textit{4 threads}} \\
50K & 2.776 $\pm$ 0.012 & 0.301 & 2.754 $\pm$ 0.012 & 0.302 & 2.900 $\pm$ 0.002 & 0.277 & 4.657 $\pm$ 0.025 & 0.107 \\
100K & 3.265 $\pm$ 0.012 & 0.260 & 3.253 $\pm$ 0.012 & 0.262 & 3.386 $\pm$ 0.034 & 0.233 & 5.269 $\pm$ 0.026 & 0.076 \\
250K & 3.948 $\pm$ 0.007 & 0.201 & 3.921 $\pm$ 0.005 & 0.203 & 4.030 $\pm$ 0.009 & 0.179 & 6.083 $\pm$ 0.020 & 0.047 \\
500K & 4.490 $\pm$ 0.011 & 0.156 & 4.468 $\pm$ 0.010 & 0.155 & 4.559 $\pm$ 0.009 & 0.135 & 6.706 $\pm$ 0.010 & 0.033 \\
1M & 5.030 $\pm$ 0.014 & 0.114 & 5.018 $\pm$ 0.005 & 0.115 & 5.109 $\pm$ 0.007 & 0.098 & 7.323 $\pm$ 0.015 & 0.023 \\
\midrule
\multicolumn{9}{l}{\textit{8 threads}} \\
50K & 2.770 $\pm$ 0.005 & 0.301 & 2.756 $\pm$ 0.008 & 0.301 & 2.901 $\pm$ 0.014 & 0.276 & 4.654 $\pm$ 0.032 & 0.109 \\
100K & 3.262 $\pm$ 0.010 & 0.259 & 3.257 $\pm$ 0.009 & 0.260 & 3.391 $\pm$ 0.018 & 0.232 & 5.268 $\pm$ 0.022 & 0.076 \\
250K & 3.946 $\pm$ 0.004 & 0.201 & 3.921 $\pm$ 0.005 & 0.203 & 4.039 $\pm$ 0.009 & 0.175 & 6.085 $\pm$ 0.017 & 0.049 \\
500K & 4.496 $\pm$ 0.005 & 0.155 & 4.469 $\pm$ 0.016 & 0.156 & 4.566 $\pm$ 0.019 & 0.135 & 6.707 $\pm$ 0.009 & 0.034 \\
1M & 5.035 $\pm$ 0.008 & 0.113 & 5.024 $\pm$ 0.005 & 0.114 & 5.113 $\pm$ 0.006 & 0.098 & 7.329 $\pm$ 0.010 & 0.023 \\
\midrule
\multicolumn{9}{l}{\textit{12 threads}} \\
50K & 2.765 $\pm$ 0.005 & 0.301 & 2.755 $\pm$ 0.009 & 0.303 & 2.902 $\pm$ 0.011 & 0.275 & 4.659 $\pm$ 0.027 & 0.106 \\
100K & 3.264 $\pm$ 0.013 & 0.259 & 3.251 $\pm$ 0.010 & 0.261 & 3.394 $\pm$ 0.024 & 0.231 & 5.261 $\pm$ 0.019 & 0.076 \\
250K & 3.949 $\pm$ 0.009 & 0.201 & 3.922 $\pm$ 0.004 & 0.204 & 4.034 $\pm$ 0.005 & 0.177 & 6.082 $\pm$ 0.018 & 0.047 \\
500K & 4.496 $\pm$ 0.007 & 0.154 & 4.472 $\pm$ 0.013 & 0.155 & 4.568 $\pm$ 0.024 & 0.135 & 6.702 $\pm$ 0.003 & 0.033 \\
1M & 5.028 $\pm$ 0.001 & 0.114 & 5.021 $\pm$ 0.012 & 0.114 & 5.118 $\pm$ 0.012 & 0.097 & 7.329 $\pm$ 0.015 & 0.024 \\
\bottomrule
\end{tabular}
\end{table}

The embeddings of \texttt{h2-tsne} and FIt-SNE are of the same quality. The KL divergence of
\texttt{h2-tsne} is higher by $0.13$--$0.78\%$, a small but systematic difference that
exceeds the spread between repetitions, and its $k$NN preservation differs by $-0.004$ to
$+0.001$, within that spread. All twenty tests satisfy the matching criterion, on the means in
Table~\ref{tab:quality} and in every individual repetition. FIt-SNE's Barnes--Hut gradient
is the least accurate of the t-SNE codes: its KL divergence is $1.5$--$4.9\%$ higher than
that of \texttt{h2-tsne}, and its $k$NN preservation is $0.017$--$0.030$ below that of the
best t-SNE code, so it fails the matching criterion in every cell. Together, Tables~\ref{tab:headline} and~\ref{tab:quality}
give the main result of this paper: \texttt{h2-tsne} computes embeddings of the same
quality as FIt-SNE in a fraction of the time.
\section{The three-dimensional sweep}
\label{app:threed}

\begin{figure}[htbp]
\centering
\includegraphics[width=\textwidth]{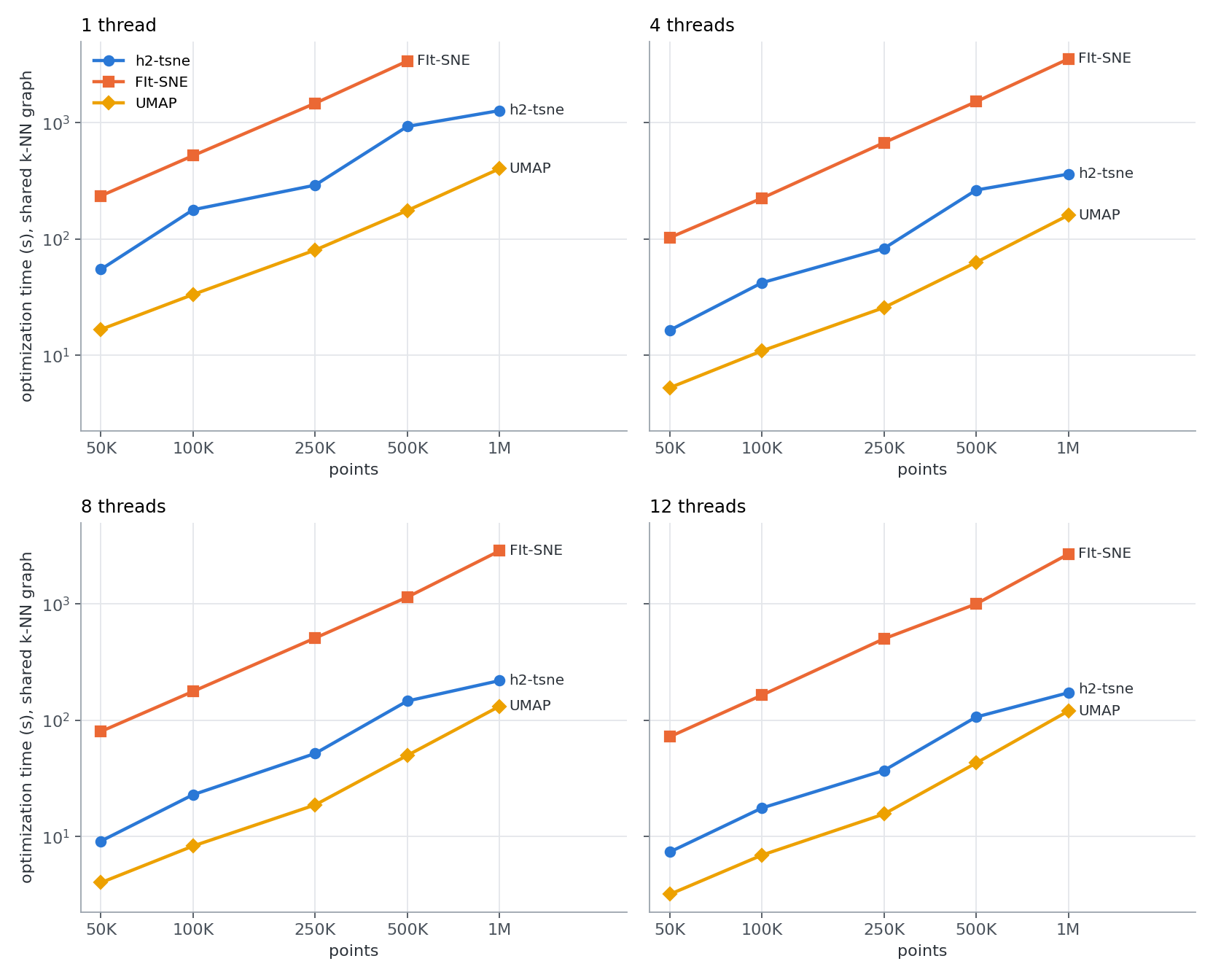}
\caption{Three-dimensional embeddings: optimization time against $N$ at $1$, $4$, $8$
and $12$ threads (left to right, then top to bottom), on log--log axes. Compare
Figure~\ref{fig:opt_time_all} for $d = 2$. The FIt-SNE
line is its Barnes--Hut gradient, not its FFT gradient.}
\label{fig:opt_time_3d}
\end{figure}

This appendix contains the results summarized in Section~\ref{sec:threed}.
Table~\ref{tab:opt_time_3d} lists the optimization times and the ratios to
\texttt{h2-tsne}, Table~\ref{tab:quality_3d} the quality against a common $P$, and
Table~\ref{tab:breakdown_3d} the breakdown into phases and the share of the front end;
Figure~\ref{fig:opt_time_3d} plots the times. The protocol is that of
Section~\ref{sec:setup} and Appendix~\ref{app:protocol} with $d = 3$ instead of $d = 2$, and
with the three-dimensional default tolerance $\varepsilon = 3\cdot10^{-2}$ of
\texttt{h2-tsne}: the far-field rank of the kernel is higher in three dimensions (a maximum
of $57$--$58$ at $10^{-2}$ and $41$ at $3\cdot10^{-2}$, with mean ranks of $13.5$ and
$10.3$), and at $250$K points $3\cdot10^{-2}$ is $9$--$19\%$ faster than $10^{-2}$ on $1$
to $12$ threads at a common-$P$ KL divergence within $0.1\%$ on average (single runs). The
sweep was run on the same machine as the $d = 2$ sweep, with no failures. Each test was run once instead of three times, so no spreads are given and the results should be read as indicative. FIt-SNE has no FFT gradient for $d > 2$ and uses its
Barnes--Hut gradient throughout; its $1$M test was run on four, eight and twelve threads
only.

For $d = 3$, the difference in the structure exploited by the two classes of methods
becomes important. An FFT-based method uses a grid with $N_g \propto N_{\mathrm{int}}^d$
nodes, and in practice neither FIt-SNE nor openTSNE provides an FFT gradient for $d > 2$:
for three components, both use their Barnes--Hut gradient. The released GPU implementations,
tsne-cuda and RAPIDS cuML, accept only $d = 2$. The $\mathcal{H}^2$ matrix has
no such restriction, since H2Pack supports $d = 3$ and the fused product of
Section~\ref{sec:cost} is written for $d \le 3$. Thus, for $d = 3$, \texttt{h2-tsne} is the
only one of these codes with an $O(N)$ repulsive gradient.

The ratio to FIt-SNE is larger than for $d = 2$:
\texttt{h2-tsne} is $2.9$--$5.1\times$ faster on one thread, $5.3$--$9.8\times$ on four,
$7.7$--$13.1\times$ on eight and $9.4$--$15.6\times$ on twelve threads. It also computes
better embeddings, with a KL divergence $1.5$--$5.1\%$ lower than that of FIt-SNE and a
higher $k$NN preservation in every test. The matching criterion of
Section~\ref{sec:quality} therefore fails at $50$K, $100$K and $1$M, and at $250$K on one
and eight threads, in favor of \texttt{h2-tsne}, and holds in the other tests. In other words,
the same quality in a fraction of the time for $d = 2$ becomes better quality in a fraction
of the time for $d = 3$. The parallel speedup is also higher, $3.3$--$4.2\times$ on four
threads, $5.6$--$7.8\times$ on eight and $7.4$--$10.2\times$ on twelve. Since the
optimization costs $3.4$--$10.9\times$ more than for $d = 2$ while the neighbor search is
unchanged, the front end falls from $48$--$63\%$ to $13$--$22\%$ of the end-to-end time.
For $d = 3$, the repulsive forces are again the main target for optimization.

These results are weaker evidence than those for $d = 2$, for two reasons. First, each test
is a single run, so no spread is available. Second, the time of \texttt{h2-tsne} itself is irregular in $N$: its
attractive pass costs about twice as much per point at $100$K and $500$K as at the
neighboring sizes, for every thread count, which also reduces the ratios at these two
sizes. We have not identified the cause. The fitted exponent of \texttt{h2-tsne} is
$1.04$--$1.08$ for $d = 3$ ($1.04$--$1.11$ over $250$K--$1$M), slightly above the
$1.00$ for $d = 2$. The $\mathcal{H}^2$ construction still scales with exponent
$0.95$--$1.00$, and the excess is in the attractive pass ($1.07$--$1.16$) and the
matrix-vector product ($1.08$--$1.11$).

\begin{table}[htbp]
\centering
\small
\caption{Three-dimensional embeddings: quality against one common perplexity-$30$ $P$,
``KL'' is $\mathrm{KL}(P\|Q)$ and ``pres.'' the $k$NN preservation at $k=10$. \texttt{h2-tsne} attains the lower KL and the
higher preservation in every cell in which FIt-SNE completed, so the matching
criterion of Section~\ref{sec:quality} fails in favor of \texttt{h2-tsne} at $50$K, $100$K and
$1$M, and at $250$K on one and eight threads. Single run per cell.}
\label{tab:quality_3d}
\begin{tabular}{l|rr|rr|rr}
\toprule
& \multicolumn{2}{c|}{\texttt{h2-tsne}} & \multicolumn{2}{c|}{FIt-SNE} & \multicolumn{2}{c}{UMAP (ref.)} \\
$N$ & KL & pres. & KL & pres. & KL & pres. \\
\midrule
\multicolumn{7}{l}{\textit{1 thread}} \\
50K & 2.531 & 0.339 & 2.643 & 0.332 & 4.679 & 0.170 \\
100K & 2.977 & 0.303 & 3.127 & 0.294 & 5.306 & 0.129 \\
250K & 3.607 & 0.270 & 3.730 & 0.260 & 6.106 & 0.094 \\
500K & 4.139 & 0.247 & 4.230 & 0.233 & 6.726 & 0.070 \\
1M & 4.673 & 0.223 & -- & -- & 7.339 & 0.055 \\
\midrule
\multicolumn{7}{l}{\textit{4 threads}} \\
50K & 2.528 & 0.339 & 2.648 & 0.332 & 4.680 & 0.168 \\
100K & 2.975 & 0.303 & 3.103 & 0.296 & 5.298 & 0.128 \\
250K & 3.625 & 0.270 & 3.721 & 0.261 & 6.102 & 0.094 \\
500K & 4.139 & 0.246 & 4.229 & 0.234 & 6.724 & 0.070 \\
1M & 4.676 & 0.223 & 4.766 & 0.206 & 7.334 & 0.057 \\
\midrule
\multicolumn{7}{l}{\textit{8 threads}} \\
50K & 2.531 & 0.337 & 2.649 & 0.332 & 4.676 & 0.171 \\
100K & 2.979 & 0.303 & 3.110 & 0.295 & 5.299 & 0.127 \\
250K & 3.609 & 0.270 & 3.728 & 0.261 & 6.106 & 0.094 \\
500K & 4.137 & 0.247 & 4.228 & 0.234 & 6.726 & 0.069 \\
1M & 4.671 & 0.223 & 4.766 & 0.206 & 7.337 & 0.056 \\
\midrule
\multicolumn{7}{l}{\textit{12 threads}} \\
50K & 2.529 & 0.337 & 2.664 & 0.331 & 4.674 & 0.168 \\
100K & 2.976 & 0.303 & 3.113 & 0.294 & 5.303 & 0.128 \\
250K & 3.617 & 0.271 & 3.721 & 0.262 & 6.105 & 0.093 \\
500K & 4.141 & 0.246 & 4.222 & 0.233 & 6.728 & 0.071 \\
1M & 4.682 & 0.223 & 4.752 & 0.208 & 7.338 & 0.055 \\
\bottomrule
\end{tabular}
\end{table}

\begin{table}[htbp]
\centering
\small
\caption{Three-dimensional embeddings: the optimization time of \texttt{h2-tsne} split into
phases (seconds, $1{,}000$ iterations), with the $k$NN front end and its share of the
end-to-end time. Compared with Table~\ref{tab:breakdown}, the attractive pass takes a
larger share than for $d=2$ ($28$--$60\%$ against $20$--$35\%$) and is irregular in $N$,
with about twice the per-point cost at $100$K and $500$K as at the neighboring sizes for
every thread count. The front end falls from $48$--$63\%$ of the total to $13$--$22\%$,
because the optimization itself costs $3.4$--$10.9\times$ more.}
\label{tab:breakdown_3d}
\begin{tabular}{lrrrrrrr}
\toprule
$N$ & optimize & attractive & rebuild & matvec & $k$NN & setup & front end \\
\midrule
\multicolumn{8}{l}{\textit{1 thread}} \\
50K & 54.8 & 20.2 (37\%) & 22.4 (41\%) & 12.0 (22\%) & 12.2 & 0.6 & 19\% \\
100K & 178.6 & 106.3 (60\%) & 43.8 (25\%) & 27.1 (15\%) & 25.3 & 1.4 & 13\% \\
250K & 290.4 & 108.9 (38\%) & 108.9 (37\%) & 71.9 (25\%) & 65.3 & 3.6 & 19\% \\
500K & 930.0 & 561.7 (60\%) & 210.0 (23\%) & 154.6 (17\%) & 133.2 & 7.6 & 13\% \\
1M & 1273.1 & 526.7 (41\%) & 413.1 (32\%) & 330.3 (26\%) & 263.3 & 16.0 & 18\% \\
\midrule
\multicolumn{8}{l}{\textit{4 threads}} \\
50K & 16.4 & 5.8 (35\%) & 6.9 (42\%) & 3.6 (22\%) & 4.0 & 0.4 & 21\% \\
100K & 42.1 & 20.5 (49\%) & 13.2 (31\%) & 7.8 (19\%) & 8.3 & 0.8 & 18\% \\
250K & 82.9 & 30.1 (36\%) & 31.7 (38\%) & 20.7 (25\%) & 19.6 & 2.1 & 21\% \\
500K & 263.7 & 155.7 (59\%) & 60.4 (23\%) & 46.3 (18\%) & 41.5 & 4.2 & 15\% \\
1M & 361.7 & 145.2 (40\%) & 118.3 (33\%) & 96.9 (27\%) & 83.9 & 9.0 & 20\% \\
\midrule
\multicolumn{8}{l}{\textit{8 threads}} \\
50K & 9.1 & 2.9 (32\%) & 3.8 (42\%) & 2.1 (23\%) & 2.1 & 0.4 & 21\% \\
100K & 22.9 & 10.3 (45\%) & 7.6 (33\%) & 4.5 (19\%) & 4.4 & 0.7 & 18\% \\
250K & 51.8 & 17.7 (34\%) & 20.5 (40\%) & 13.0 (25\%) & 12.0 & 1.8 & 21\% \\
500K & 146.4 & 82.1 (56\%) & 36.7 (25\%) & 26.5 (18\%) & 23.1 & 3.5 & 15\% \\
1M & 219.3 & 84.4 (39\%) & 75.5 (34\%) & 58.0 (26\%) & 46.5 & 7.5 & 20\% \\
\midrule
\multicolumn{8}{l}{\textit{12 threads}} \\
50K & 7.4 & 2.1 (28\%) & 3.1 (42\%) & 1.7 (24\%) & 1.6 & 0.4 & 21\% \\
100K & 17.6 & 7.3 (41\%) & 6.1 (34\%) & 3.6 (21\%) & 3.4 & 0.7 & 19\% \\
250K & 36.9 & 12.0 (32\%) & 14.8 (40\%) & 9.5 (26\%) & 8.4 & 1.7 & 22\% \\
500K & 106.6 & 56.5 (53\%) & 28.7 (27\%) & 20.4 (19\%) & 17.5 & 3.3 & 16\% \\
1M & 172.4 & 63.7 (37\%) & 62.2 (36\%) & 45.1 (26\%) & 35.0 & 7.0 & 20\% \\
\bottomrule
\end{tabular}
\end{table}

\end{document}